\documentclass[11pt]{article}

\def\RAPSPreprint{1}
\usepackage[preprint]{acl}
\usepackage{times}
\usepackage{latexsym}

\usepackage[T1]{fontenc}

\usepackage[utf8]{inputenc}

\usepackage{microtype}

\usepackage{inconsolata}

\usepackage{graphicx}
\usepackage{amsmath,amssymb}
\usepackage{booktabs}
\usepackage{tabularx}
\usepackage{colortbl}
\definecolor{resultgroup}{RGB}{233,238,243}

\title{Shortening Reasoning Traces in Quantized Models\\
via Risk-Adaptive Probe Scheduling}

\author{
  \textbf{Zhilei Liu\textsuperscript{1,2}}\quad
  \textbf{Peisong Wang\textsuperscript{1,2}\thanks{Corresponding author.}}\quad
  \textbf{Yuantian Shao\textsuperscript{1,4}}\quad
  \textbf{Chuangyi Li\textsuperscript{1,2}}\\
  \textbf{Yuanteng Chen\textsuperscript{1,2,3}}\quad
  \textbf{Qinghao Hu\textsuperscript{1,2}}\quad
  \textbf{Gang Li\textsuperscript{1,2}}\quad
  \textbf{Jian Cheng\textsuperscript{1,2,3}}\\[3pt]
  {\normalfont\textsuperscript{1}Institute of Automation, Chinese Academy of Sciences}\\
  {\normalfont\textsuperscript{2}School of Artificial Intelligence, University of Chinese Academy of Sciences}\\
  {\normalfont\textsuperscript{3}Zhongguancun Academy\qquad\textsuperscript{4}NJUST}
}

\begin{document}
\ifdefined\RAPSPreprint\setcounter{footnote}{1}\fi
\maketitle
\begin{abstract}
Low-bit quantization reduces per-token decoding costs, but quantized reasoning models often generate longer trajectories that offset these savings.
Prior work seeks to reduce redundant reasoning but often relies on stopping cues that quantization can alter.
We observe that asking quantized models for short answers during reasoning often yields stable, correct answers well before generation ends.
This creates an opportunity to shorten reasoning through answer consistency, but closely spaced probes can repeat a temporary error, while widely spaced probes prolong redundant generation.
We therefore propose Risk-Adaptive Probe Scheduling (RAPS), which builds a lightweight risk estimator using a small calibration set to adaptively choose a probe interval for each question and stops when two consecutive probe answers agree.
Across four GPTQ W4A4 models and six benchmarks, RAPS improves mean accuracy by 14.61 percentage points and reduces generated-token cost by 50.8\% on average relative to unmodified generation with the same quantized models, including all probe outputs.
Qwen3.5-27B achieves $1.20\times$ to $3.61\times$ measured speedups on five benchmarks.
\end{abstract}

\section{Introduction}
\label{sec:introduction}

\begin{figure}[!t]
\centering
\includegraphics[width=\columnwidth]{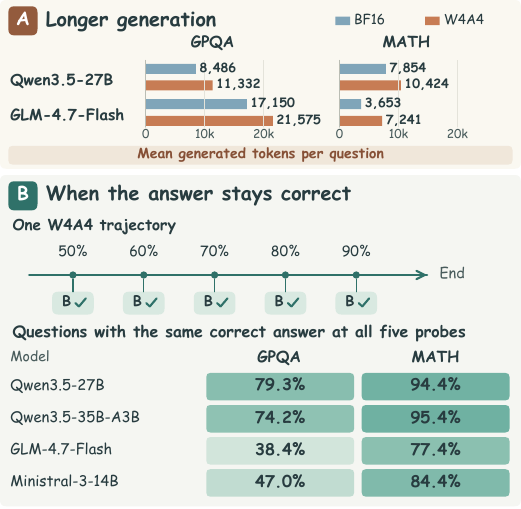}
\caption{Quantization and early answer stability.
(A) Mean Vanilla output tokens under BF16 and GPTQ W4A4 on both evaluated tasks.
(B) For each W4A4 model and task, cells show the percentage of all questions yielding the same correct answer at all five probes (50\% to 90\% of full output length).
}
\label{fig:intro-ab}
\end{figure}

Low-bit quantization represents model weights and activations with fewer bits, reducing memory traffic and enabling faster matrix multiplication~\citep{ashkboos2024quarot}.
This can shorten the time needed to generate each token.
However, recent studies find that quantized reasoning models often generate longer reasoning traces~\citep{lotfi2026quantized,lian2026inflation}.
Figure~\ref{fig:intro-ab}A illustrates this trend, with both models generating more tokens under W4A4 than BF16 on MATH-500 and GPQA.
The additional decoding steps can offset per-token speedups and even increase end-to-end inference latency~\citep{lian2026inflation}.
Realizing the efficiency gains of quantization therefore requires controlling the cost of longer reasoning.

\begin{figure}[t]
\centering
\includegraphics[width=\columnwidth]{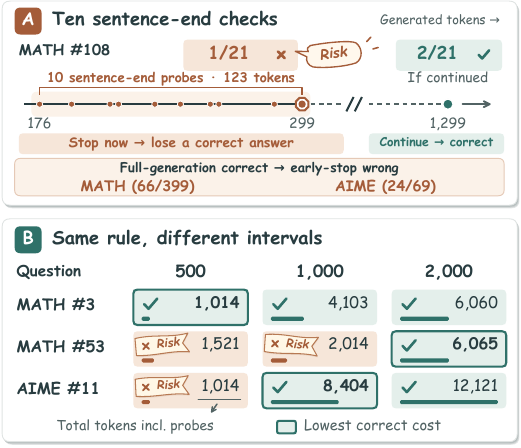}
\caption{Probe timing in Qwen3.5-27B W4A4.
(A) Ten sentence-end probes agree on a wrong answer before a later diagnostic probe returns the correct answer.
Fractions report answer losses among full-generation-correct questions.
(B) Token costs under two-answer agreement, with Risk marking answer loss and outlines marking the cheapest correct interval among six tested.
}
\label{fig:probe-interval}
\end{figure}

For unquantized reasoning models, prior work has explored early stopping as a way to avoid unnecessary generation, using signals from the evolving reasoning trace to decide when to stop.
For example, the marker-based version of DEER~\citep{yang2025deer} and the discourse-based implementation of TRACE~\citep{li2026trace} check answers at cues such as \emph{Wait}, using answer confidence or confidence together with consistency to decide whether to stop.
However, quantization affects both the signals used to assess answers and the markers that trigger these checks.
It shifts token probability distributions, with larger deviations at high-entropy reasoning branch points~\citep{lotfi2026quantized}.
Such shifts can perturb stopping decisions based on probability-derived confidence.
Meanwhile, quantization increases the propensity to generate markers such as \emph{Wait} and \emph{But}~\citep{lotfi2026quantized}, altering the frequency and timing of marker-triggered checks.
These observations motivate a way to assess reasoning progress without relying on token-level confidence scores or waiting for particular markers in the reasoning trace.

We therefore examine whether the model's answers at different points in reasoning can provide such a signal.
At fixed fractions of each trajectory, we end thinking and ask the model to answer.
Each probe generates a short answer in a separate branch and is scheduled by token count rather than reasoning markers.
Figure~\ref{fig:intro-ab}B shows that a large portion of quantized reasoning trajectories consistently yield the same correct answer before generation ends.
This makes answer consistency a natural signal of sufficient reasoning.
Yet sentence-level Answer Consistency~\citep{liu2025convergence} can be misleading.
Figure~\ref{fig:probe-interval}A shows ten probes clustered within a short reasoning segment agreeing on the same wrong answer that further reasoning can correct.
Stopping there may yield an incorrect answer to a question the same model would answer correctly with full generation.
We call this possibility \emph{answer-loss risk}.

To understand this risk, we examine how much reasoning separates probes.
With two consecutive matching probe answers as the stopping rule, Figure~\ref{fig:probe-interval}B shows that short intervals already yield correct answers on some questions, so extending them only adds cost.
For others, changing the interval switches the answer between correct and incorrect.
\textbf{Interval selection must therefore balance earlier stopping with the risk of losing an otherwise correct answer.}
We model answer-loss risk for each question and interval, using these estimates to choose suitable probe spacing.

We propose \textbf{Risk-Adaptive Probe Scheduling (RAPS)}, which trains a lightweight risk estimator on interval-specific answer losses from a small, independent calibration set.
At inference, RAPS adaptively predicts risk scores for candidate intervals from the question representation, selects the shortest interval meeting a risk-score threshold, and uses the same agreement rule to stop.

Our contributions are threefold.
\begin{itemize}
\ifdefined\RAPSPreprint\setlength{\itemsep}{1pt}\setlength{\parsep}{0pt}\setlength{\parskip}{0pt}\fi
\item We reveal that quantized models can yield stable, correct answers early without marker-triggered probes, while suitable intervals vary across questions.

\item We propose RAPS to model answer-loss risk and choose each question's probe interval.

\item Across models and benchmarks, RAPS improves mean accuracy while reducing total token cost, including probe outputs.
These savings also lower measured inference latency.
\end{itemize}

\begin{figure*}[!t]
\centering
\includegraphics[width=\textwidth]{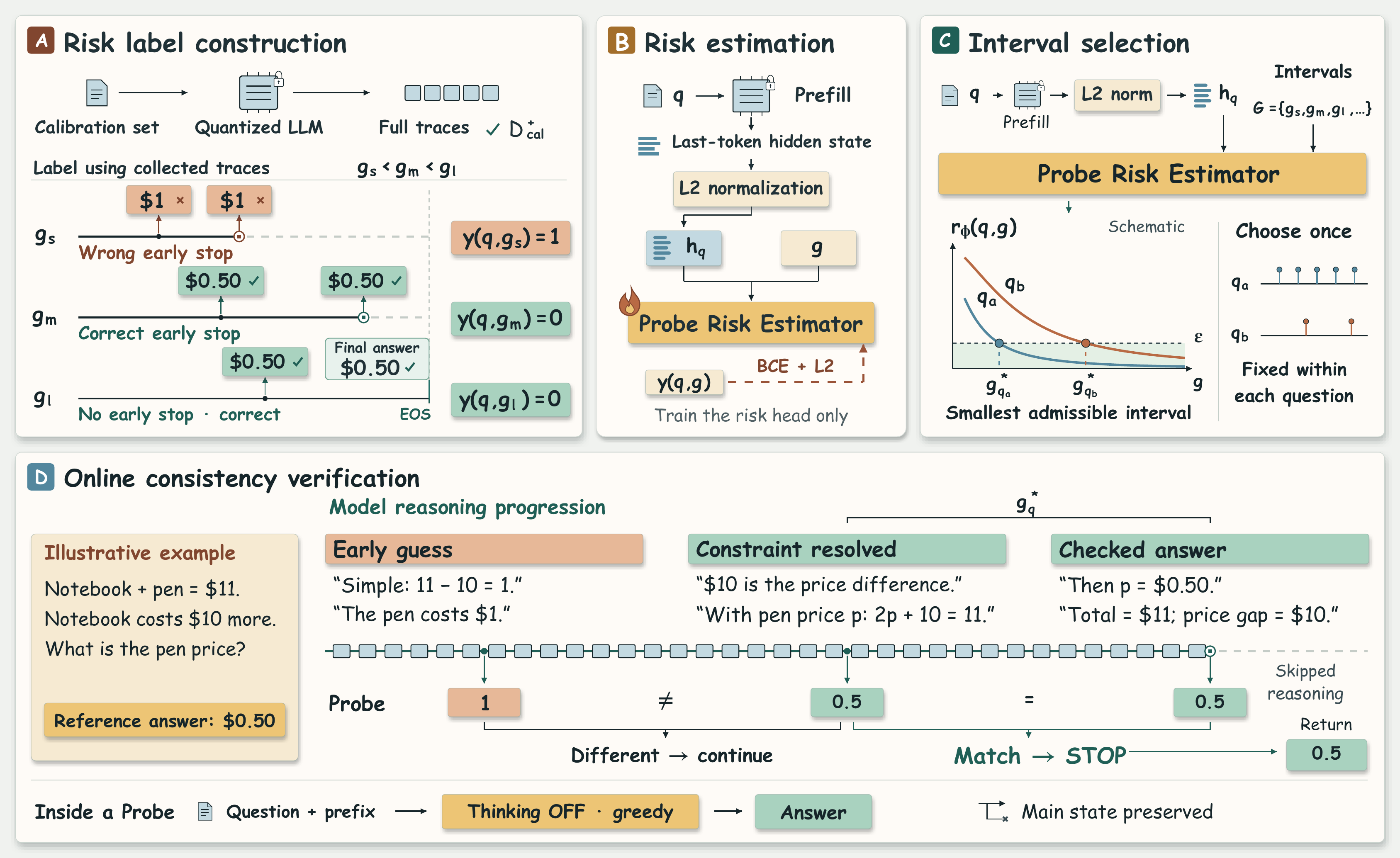}
\caption{Overview of Risk-Adaptive Probe Scheduling.
(A) Construct risk labels by evaluating intervals on correctly answered calibration trajectories.
(B) Train the Probe Risk Estimator using question representations, intervals, and labels.
(C) Select each question's shortest interval satisfying the risk-score threshold.
(D) Probe independent answer branches and stop after two consecutive valid normalized answers agree.
}
\label{fig:method-overview}
\end{figure*}

\section{Related Work}
\label{sec:related-work}

\paragraph{Quantized reasoning.}
GPTQ and AWQ reduce weight quantization error through approximate second-order compensation and activation-aware scaling, respectively~\citep{frantar2023gptq,lin2024awq}.
Rotations and learned transformations further improve low-bit representations in QuaRot, SpinQuant, and FlatQuant~\citep{ashkboos2024quarot,liu2025spinquant,sun2025flatquant}, while ReQAT targets FP4 reasoning through quantization-aware training~\citep{lee2026reqat}.
Quantization can also lengthen reasoning on correctly answered questions, offsetting savings from faster token generation~\citep{lian2026inflation}.
Overthinking Penalty (OT-Penalty) and RATIO address altered generation with predefined marker penalties and model-specific token penalties, respectively~\citep{lotfi2026quantized,bao2026ratio}.
Loop recovery retrieves earlier answers or invokes FP16 support~\citep{alimaskina2026extreme}.

\paragraph{Reasoning budgets and compression.}
Generation budgets can be imposed during decoding, as in s1~\citep{muennighoff2025s1}, or estimated for each problem, as in TALE~\citep{han2025tale}.
TokenSkip and ShorterBetter instead train models to omit reasoning tokens or favor shorter correct responses~\citep{xia2025tokenskip,yi2025shorterbetter}.

\paragraph{Online early stopping.}
DEER and CoDE-Stop evaluate answer confidence, TRACE combines confidence with consistency, and RCPD tracks termination-token ranks~\citep{yang2025deer,hosseini2026code,li2026trace,wei-etal-2026-evolution}.
Other criteria use attention states or uncertainty tests~\citep{li2026asag,xie2026statistical}.
The marker-based DEER and discourse-based TRACE implementations trigger checks at reasoning cues, whereas Answer Consistency uses sentence boundaries~\citep{yang2025deer,li2026trace,liu2025convergence}.
REFRAIN~\citep{sun2026refrain} combines reflection cues with semantic similarity and adapts the redundancy threshold using a bandit controller.
RAPS instead predicts answer-loss risk to select each question's probe interval, keeping the two-answer agreement rule fixed.

\section{Method}
\label{sec:method}

We seek short probe intervals to detect stable answers early, but closely spaced probes may repeat a temporary wrong answer.
We therefore base interval selection on the risk that early stopping turns a correct full-generation answer into an incorrect one.
We introduce \textbf{Risk-Adaptive Probe Scheduling (RAPS)}, which learns this answer-loss risk for each question and candidate interval under the two-answer agreement rule.
It then selects the shortest interval meeting a risk-score threshold (Figure~\ref{fig:method-overview}).

\subsection{Risk Label Construction}
To measure this answer-loss risk, we evaluate each candidate interval on calibration questions answered correctly by full generation.

Let $\mathcal{D}_{\mathrm{cal}}=\{(q,a_q^\star)\}$ be an independent calibration set and $\mathcal{G}=\{g_1<\cdots<g_M\}$ the candidate token intervals.
Here, $q$ denotes a question and $a_q^\star$ its reference answer.
Full generation by the frozen quantized model produces a trajectory $\tau_q$ and a final answer $\hat a_q^{\mathrm{full}}$.
The task-specific correctness function $\operatorname{Eval}(\hat a,a_q^\star)$ returns 1 when the candidate answer $\hat a$ is judged correct against the reference and 0 otherwise.
We retain the subset
\begin{equation}
\begin{split}
\mathcal{D}_{\mathrm{cal}}^+
=\bigl\{(q,a_q^\star)\in\mathcal{D}_{\mathrm{cal}}:\qquad\\
\operatorname{Eval}(\hat a_q^{\mathrm{full}},a_q^\star)=1\bigr\}.
\end{split}
\label{eq:cal-positive}
\end{equation}
For each $g\in\mathcal G$, $\mathcal R_g$ probes the same trajectory every $g$ tokens and stops after two consecutive answers agree, yielding $\hat a_{q,g}=\mathcal R_g(q,\tau_q)$.
It returns the agreed answer at early stopping, or the full-generation answer if generation ends first.
We define the risk label as
\begin{equation}
y(q,g)=1-\operatorname{Eval}(\hat a_{q,g},a_q^\star),
\qquad q\in\mathcal{D}_{\mathrm{cal}}^+.
\label{eq:counterfactual-label}
\end{equation}
A label of 1 records an answer lost through early stopping, while 0 records no answer loss.
These labels provide interval-specific supervision on answer loss, helping the estimator identify intervals that preserve correct answers.

\subsection{Probe Risk Estimation}
On a new question, the scheduler must choose an interval before observing the reasoning trajectory.
We therefore train an estimator on the labels above to predict answer-loss risk from the question representation and candidate interval.

After prefill, we reuse the final-layer hidden state $\mathbf u_q\in\mathbb R^d$ at the last prompt token.
L2 normalization yields $\mathbf h_q=\mathbf u_q/\max(\|\mathbf u_q\|_2,\delta)$, where $\delta>0$ ensures numerical stability.
An affine readout $s_\phi(q)=\mathbf w^\top\mathbf h_q+b$, with learned weights $\mathbf w$ and bias $b$, gives the question's baseline risk logit.

Longer intervals allow more reasoning between checks, and our fixed-interval experiments show lower aggregate answer-loss rates as spacing increases.
We encode this trend with an interval adjustment to the baseline risk logit, giving the \textbf{Probe Risk Estimator}
\begin{equation}
\begin{aligned}
z_\phi(q,g)&=s_\phi(q)-\alpha\log_2 g,\\
r_\phi(q,g)&=\sigma\!\left(z_\phi(q,g)\right).
\end{aligned}
\label{eq:probe-risk}
\end{equation}
Here, $\sigma$ is the sigmoid, and we share the learned coefficient $\alpha\geq0$ across questions to estimate the interval effect from a small calibration set.
Logarithmic spacing models relative changes, so doubling $g$ lowers the risk logit by $\alpha$.
Further discussion appears in Appendix~\ref{app:interval-risk-trend}.

We fit $\phi=(\mathbf w,b,\alpha)$ over the set $\mathcal S$ of valid labeled pairs of questions and intervals using
\begin{equation}
\begin{aligned}
\mathcal L(\phi)
={}&\frac{1}{|\mathcal S|}\sum_{(q,g)\in\mathcal S}
\ell_{\mathrm{BCE}}\!\left(y(q,g),r_\phi(q,g)\right)\\
&+\frac{\lambda}{2}\|\mathbf w\|_2^2.
\end{aligned}
\label{eq:risk-loss}
\end{equation}
Here, $\ell_{\mathrm{BCE}}$ is binary cross-entropy for predicting interval-dependent answer-loss risk.
It penalizes low scores for answer-loss labels and high scores for answer-preserving labels.
The learned scores guide the choice of short intervals that preserve correct answers.
The L2 penalty on $\mathbf w$, weighted by $\lambda\geq0$, limits overfitting~\citep{tomihari2024understanding}.
Training updates only these $d+2$ parameters and leaves the quantized backbone frozen.

\newlength{\rapssavedtextfloatsep}
\newlength{\rapssaveddbltextfloatsep}
\setlength{\rapssavedtextfloatsep}{\textfloatsep}
\setlength{\rapssaveddbltextfloatsep}{\dbltextfloatsep}
\setlength{\textfloatsep}{14pt plus 2pt minus 2pt}
\setlength{\dbltextfloatsep}{16pt plus 2pt minus 2pt}

\begin{table*}[!t]
\centering
\begingroup

\definecolor{bf16rule}{RGB}{208,214,220}
\fontsize{8.3}{10}\selectfont
\setlength{\tabcolsep}{2pt}
\renewcommand{\arraystretch}{1.08}
\begin{tabular*}{\textwidth}{@{\extracolsep{\fill}}>{\hspace{4pt}}l*{6}{rr}@{}}
\toprule
Method & \multicolumn{2}{c}{GSM8K} & \multicolumn{2}{c}{MATH} & \multicolumn{2}{c}{MMLU-Pro} & \multicolumn{2}{c}{GPQA} & \multicolumn{2}{c}{AIME23--26} & \multicolumn{2}{c}{LCB} \\
\cmidrule(lr){2-3}\cmidrule(lr){4-5}\cmidrule(lr){6-7}\cmidrule(lr){8-9}\cmidrule(lr){10-11}\cmidrule(l){12-13}
 & Acc.$\uparrow$ & Tok.$\downarrow$ & Acc.$\uparrow$ & Tok.$\downarrow$ & Acc.$\uparrow$ & Tok.$\downarrow$ & Acc.$\uparrow$ & Tok.$\downarrow$ & Acc.$\uparrow$ & Tok.$\downarrow$ & Acc.$\uparrow$ & Tok.$\downarrow$ \\
\midrule
\rowcolor{resultgroup}
\multicolumn{13}{l}{\strut\textbf{Qwen3.5-27B}} \\

Vanilla (BF16) & 96.59 & 1,634 & 92.80 & 7,854 & 82.67 & 5,288 & 86.87 & 8,486 & 85.83 & 16,243 & 56.57 & 25,322 \\
\arrayrulecolor{bf16rule}\cmidrule[0.25pt](lr){1-13}\arrayrulecolor{black}
Vanilla (W4A4) & 92.27 & 3,112 & 79.80 & 10,424 & 76.33 & 6,990 & 72.22 & 11,332 & \underline{57.50} & 20,183 & 27.43 & 27,516 \\
DEER (W4A4) & 94.31 & 2,331 & 88.60 & 7,087 & 72.00 & 8,039 & 72.22 & 11,511 & 54.17 & 20,390 & \underline{29.71} & \underline{24,729} \\
TRACE (W4A4) & 96.36 & 1,727 & 86.60 & 7,498 & 78.67 & \underline{4,509} & \textbf{81.82} & \underline{8,074} & \textbf{69.17} & \underline{17,080} & \multicolumn{2}{c}{N/A} \\
RCPD (W4A4) & \textbf{96.59} & \underline{1,370} & \underline{93.40} & \textbf{5,751} & \underline{79.67} & 4,958 & 71.72 & 9,373 & 55.00 & 18,885 & 28.00 & 25,335 \\
OT-Penalty (W4A4) & 92.65 & 2,726 & 83.20 & 9,269 & 74.33 & 6,874 & \underline{74.75} & 10,094 & 56.67 & 19,853 & 29.14 & 26,443 \\
\textbf{RAPS (W4A4)} & \underline{96.51} & \textbf{1,254} & \textbf{95.00} & \underline{6,461} & \textbf{80.33} & \textbf{2,773} & \textbf{81.82} & \textbf{5,599} & \textbf{69.17} & \textbf{15,862} & \textbf{36.57} & \textbf{21,291} \\
\addlinespace[3pt]
\rowcolor{resultgroup}
\multicolumn{13}{l}{\strut\textbf{Qwen3.5-35B-A3B}} \\

Vanilla (BF16) & 96.97 & 1,579 & 95.40 & 6,378 & 80.33 & 5,368 & 82.83 & 8,554 & 80.83 & 17,507 & 49.14 & 23,759 \\
\arrayrulecolor{bf16rule}\cmidrule[0.25pt](lr){1-13}\arrayrulecolor{black}
Vanilla (W4A4) & 79.08 & 7,953 & 49.60 & 20,052 & 59.33 & 13,556 & 55.56 & 16,648 & 39.17 & 26,177 & 16.57 & 30,749 \\
DEER (W4A4) & 83.55 & 6,148 & 71.40 & 14,125 & 60.67 & 13,465 & 57.07 & 16,456 & 45.83 & 25,659 & \underline{20.00} & \underline{28,387} \\
TRACE (W4A4) & \underline{94.01} & \underline{2,600} & 78.20 & 11,191 & \textbf{77.33} & \underline{5,618} & \textbf{73.23} & \underline{10,351} & \underline{57.50} & \underline{22,628} & \multicolumn{2}{c}{N/A} \\
RCPD (W4A4) & 92.34 & 3,391 & \underline{82.00} & \underline{10,955} & 72.67 & 8,753 & 66.67 & 13,016 & 43.33 & 25,459 & 18.29 & 29,292 \\
OT-Penalty (W4A4) & 81.96 & 6,747 & 52.20 & 19,222 & 62.67 & 11,849 & 62.63 & 14,206 & 36.67 & 26,679 & 18.29 & 29,811 \\
\textbf{RAPS (W4A4)} & \textbf{95.83} & \textbf{1,017} & \textbf{93.80} & \textbf{9,351} & \underline{77.00} & \textbf{1,509} & \underline{70.20} & \textbf{4,114} & \textbf{62.50} & \textbf{20,344} & \textbf{25.71} & \textbf{24,542} \\
\addlinespace[3pt]
\rowcolor{resultgroup}
\multicolumn{13}{l}{\strut\textbf{GLM-4.7-Flash}} \\

Vanilla (BF16) & 94.09 & 1,115 & 95.80 & 3,653 & 63.33 & 10,016 & 54.04 & 17,150 & 57.50 & 20,139 & 37.71 & 21,236 \\
\arrayrulecolor{bf16rule}\cmidrule[0.25pt](lr){1-13}\arrayrulecolor{black}
Vanilla (W4A4) & 86.28 & 3,395 & 82.40 & 7,241 & 56.33 & 11,755 & 33.33 & 21,575 & 30.83 & 25,373 & 24.00 & 23,330 \\
DEER (W4A4) & 86.66 & 3,117 & 83.80 & 6,702 & 59.00 & 10,510 & 29.29 & 21,287 & 31.67 & 26,190 & 22.29 & 24,858 \\
TRACE (W4A4) & 88.17 & 2,687 & 82.60 & \underline{5,315} & \underline{63.67} & \underline{8,754} & \underline{36.87} & \underline{17,300} & \underline{36.67} & \underline{20,218} & \multicolumn{2}{c}{N/A} \\
RCPD (W4A4) & \underline{89.39} & \underline{2,086} & 83.20 & 6,799 & 59.33 & 9,411 & 32.32 & 20,855 & 29.17 & 26,063 & 21.14 & 23,477 \\
OT-Penalty (W4A4) & 88.78 & 2,575 & \underline{86.00} & 5,686 & 58.33 & 9,646 & 30.30 & 20,103 & 29.17 & 24,019 & \underline{26.29} & \underline{23,073} \\
\textbf{RAPS (W4A4)} & \textbf{90.07} & \textbf{858} & \textbf{89.80} & \textbf{3,841} & \textbf{67.67} & \textbf{2,643} & \textbf{56.06} & \textbf{5,382} & \textbf{42.50} & \textbf{17,625} & \textbf{29.71} & \textbf{17,937} \\
\addlinespace[3pt]
\rowcolor{resultgroup}
\multicolumn{13}{l}{\strut\textbf{Ministral-3-14B-Reasoning-2512}} \\

Vanilla (BF16) & 61.56 & 12,668 & 94.60 & 6,037 & 23.67 & 25,268 & 41.92 & 18,462 & 65.83 & 21,742 & 60.00 & 18,730 \\
\arrayrulecolor{bf16rule}\cmidrule[0.25pt](lr){1-13}\arrayrulecolor{black}
Vanilla (W4A4) & 56.56 & 14,511 & 89.00 & 7,566 & 26.00 & 23,769 & 37.37 & 20,251 & 41.67 & 23,958 & 38.29 & 21,627 \\
DEER (W4A4) & 57.09 & 14,453 & 89.60 & 6,694 & 32.33 & 22,134 & 29.80 & 20,175 & \textbf{48.33} & 23,256 & 33.14 & 22,256 \\
TRACE (W4A4) & \underline{91.89} & \underline{2,703} & \underline{91.20} & 6,860 & \underline{62.33} & \underline{8,412} & \underline{50.00} & \underline{11,764} & 43.33 & \underline{22,484} & \multicolumn{2}{c}{N/A} \\
RCPD (W4A4) & 67.02 & 12,208 & 90.40 & 7,076 & 32.00 & 22,128 & 37.88 & 19,356 & \textbf{48.33} & 23,271 & \underline{39.43} & 22,418 \\
OT-Penalty (W4A4) & 62.55 & 12,487 & \underline{91.20} & \underline{6,667} & 31.33 & 21,378 & 40.40 & 18,098 & 42.50 & 23,155 & 37.71 & \underline{21,476} \\
\textbf{RAPS (W4A4)} & \textbf{94.62} & \textbf{2,207} & \textbf{94.40} & \textbf{5,554} & \textbf{66.67} & \textbf{3,816} & \textbf{54.55} & \textbf{5,358} & \underline{45.83} & \textbf{19,372} & \textbf{41.14} & \textbf{20,736} \\
\bottomrule
\end{tabular*}
\endgroup
\caption{GPTQ W4A4 results with BF16 references under greedy decoding.
Acc. denotes accuracy (\%).
Tok. denotes mean generated tokens per question, including probe outputs.
OT-Penalty denotes Overthinking Penalty.
\textbf{Bold} and \underline{underline} mark the best and second-best distinct values among W4A4 methods for each model and task, including ties.
N/A denotes unavailable results.
}
\label{tab:main-gptq}
\end{table*}

\begin{figure*}[!t]
\centering
\includegraphics[width=\textwidth]{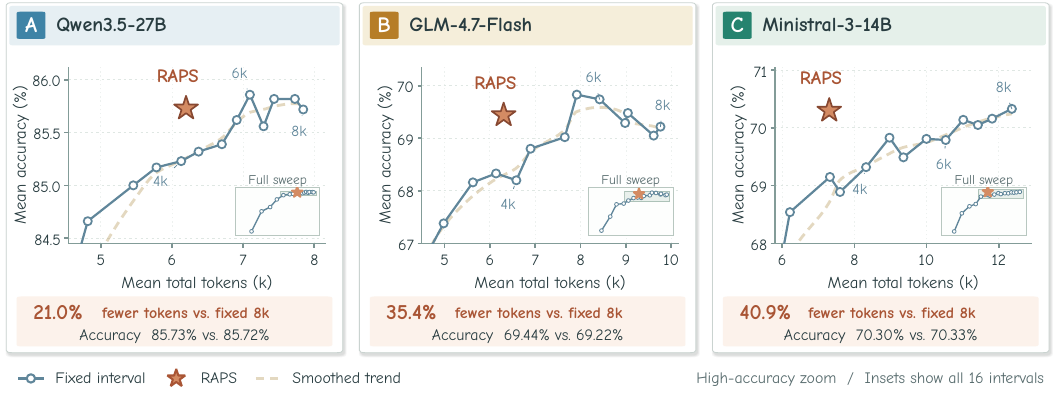}
\caption{High-accuracy views of the interval ablation, with both metrics averaged equally over five benchmarks.
The upper left indicates higher accuracy and lower token cost.
Insets show all 16 fixed intervals and mark the enlarged region with shading.
Circles mark fixed intervals connected in increasing order, while stars denote RAPS.
Pale dashed curves show five-point smoothed trends.
Callouts compare accuracy and tokens with fixed 8k.
}
\label{fig:ablation-adaptive}
\end{figure*}
\subsection{Risk-Adaptive Interval Selection}
At inference time, the trained risk estimator scores all candidate intervals once for the current question.
To check answers early while controlling predicted answer-loss risk, we retain intervals with scores at most $\epsilon$ and select the shortest one.
\begin{equation}
\mathcal A_\epsilon(q)=\{g\in\mathcal G:r_\phi(q,g)\leq\epsilon\}.
\end{equation}
\begin{equation}
g_q^*=\begin{cases}
\min\mathcal A_\epsilon(q),&\mathcal A_\epsilon(q)\ne\varnothing,\\
g_{\max},&\text{otherwise}.
\end{cases}
\label{eq:interval-selection}
\end{equation}
Thus, we check sooner when a short interval meets the threshold and allow more reasoning between probes otherwise.
If no candidate meets the threshold, we use the largest interval $g_{\max}=\max\mathcal G$.
The interval stays fixed throughout generation, while the scheduling hyperparameter $\epsilon$ balances answer retention and generation cost.

\subsection{Online Answer-Consistency Verification}
Figure~\ref{fig:method-overview}D illustrates the online procedure, with answer probes spaced by the selected interval $g_q^*$ along the main reasoning trajectory.
At checkpoint $t_k=kg_q^*$, let $\tau_q^{\leq t_k}$ denote the main reasoning prefix through generated token $t_k$.
The probe operator $\mathcal P$ copies this prefix into an independent branch, appends the model-native thinking terminator, and greedily generates a candidate answer $a_k$.
\begin{equation}
a_k=\mathcal P(q,\tau_q^{\leq t_k}).
\end{equation}
For tasks with canonical answers, $\operatorname{Norm}$ extracts a standardized answer representation $\bar a_k=\operatorname{Norm}(a_k)$ for comparison.
For consecutive valid probes, the stopping indicator is
\begin{equation}
S_k=\mathbb I\!\left[\bar a_{k-1}=\bar a_k\right].
\label{eq:online-consistency}
\end{equation}
We stop at the first $S_k=1$ and return the agreed answer.
In the illustrated example, the answer changes from \$1 to \$0.50, so reasoning continues.
When the next probe again gives \$0.50, RAPS stops.
Whenever reasoning continues, we discard the probe branch and resume from the unchanged main state.
If generation ends naturally, we return the model's final answer.
For code tasks, probes elicit algorithmic plans, and semantic agreement between consecutive valid plans triggers final code generation.
All tasks share the risk estimator and interval selection rule, with answer validity and agreement checks adapted to their output formats.

\section{Experiment}
\label{sec:experiment}

\subsection{Experimental Setup}
\label{sec:experimental-setup}

\paragraph{Evaluation protocol.}
Our main experiments follow the evaluation protocol of DEER~\citep{yang2025deer}.
We use greedy decoding throughout the main experiments to reduce sampling randomness.

We compare all methods under the same generation budget using their respective stopping rules (Table~\ref{tab:main-gptq}).
Correctness is determined by the task evaluator, and termination states are analyzed separately in Appendix~\ref{app:termination-outcomes}.

\paragraph{Baselines.}
We compare RAPS with four efficient-reasoning baselines and unmodified generation (Vanilla).
\textbf{DEER} probes reasoning transitions and exits when a trial answer exceeds a confidence threshold~\citep{yang2025deer}.
\textbf{TRACE} aggregates answer consistency and confidence over recent reasoning steps to determine when to stop~\citep{li2026trace}.
\textbf{RCPD} detects reasoning completion from temporal changes in the rank of the thinking-termination token~\citep{wei-etal-2026-evolution}.
\textbf{OT-Penalty} applies a logit penalty to curated overthinking markers to suppress redundant reasoning in quantized models~\citep{lotfi2026quantized}.
We additionally compare with Answer Consistency in Appendix~\ref{app:early-stop}.

\paragraph{Models and tasks.}
We evaluate Qwen3.5-27B and Qwen3.5-35B-A3B~\citep{qwen2026qwen35}, GLM-4.7-Flash~\citep{zai2026glm47flash}, and Ministral-3-14B-Reasoning-2512~\citep{mistral2025ministral14b} under AWQ and GPTQ W4A4.
The benchmarks are GSM8K~\citep{cobbe2021gsm8k}, MATH-500~\citep{hendrycks2021math,lightman2024verify}, MMLU-Pro~\citep{wang2024mmlupro}, GPQA Diamond~\citep{rein2024gpqa}, AIME 2023--2026~\citep{maaAime}, and LiveCodeBench (LCB)~\citep{jain2025livecodebench}.
Throughout this paper, MMLU-Pro refers to a fixed subset of 300 questions randomly sampled from the full benchmark.
GPTQ results appear in Table~\ref{tab:main-gptq}, with AWQ results in Appendix~\ref{app:awq-results}.
We report accuracy and mean generated-token cost per question, counting main reasoning, final answers, and probe outputs as detailed in Appendix~\ref{app:figure-measurement}.

\paragraph{Risk-estimator calibration data.}
We prepare 600 calibration questions covering mathematics, knowledge, science, and code.
Source sampling weights are 12.5\% for GSM8K train~\citep{cobbe2021gsm8k}, 18.75\% each for MATH train~\citep{hendrycks2021math}, OpenR1-Math-220k~\citep{openr12025math}, MMLU validation~\citep{hendrycks2021mmlu}, and CodeContests train~\citep{li2022alphacode}, and 6.25\% each for ARC-Challenge train~\citep{clark2018arc} and MBPP train~\citep{austin2021mbpp}.
Within MMLU, STEM and other subjects receive sampling weights of two thirds and one third, respectively.
For each target quantized model, we generate full trajectories and retain correctly answered questions as $\mathcal D_{\mathrm{cal}}^+$ for risk-estimator training.
This yields approximately 400 retained questions per quantization setting.

\paragraph{Probe scheduling configuration.}
Our 16 candidate intervals are
\begin{equation}
\mathcal G = \{500,\,1{,}000,\,1{,}500,\,\ldots,\,8{,}000\}.
\label{eq:candidate-intervals}
\end{equation}
We use $\epsilon=0.03$ across all models and benchmarks.
If no interval satisfies this threshold, we use $g_{\max}=8{,}000$ tokens for subsequent probes.

\subsection{Main Results}
\label{sec:main-results}

\paragraph{Overall performance.}
Across the 24 GPTQ combinations of models and tasks in Table~\ref{tab:main-gptq}, RAPS achieves the highest accuracy among W4A4 methods in 20, including ties, and the lowest total token cost in 23.
It improves accuracy and reduces token cost relative to Vanilla in all configurations.
With equal weight assigned to each configuration, the mean accuracy gain is 14.61 percentage points and the mean token reduction is 50.8\%, including all probe outputs.

\paragraph{Comparison with efficient-reasoning baselines.}
On Qwen3.5-35B-A3B's MATH task, RAPS reaches 93.80\% accuracy, exceeding the strongest baseline, RCPD, by 11.80 percentage points while using 14.6\% fewer tokens (9,351 vs.\ 10,955).
On GLM-4.7-Flash's GPQA task, it raises accuracy from TRACE's 36.87\% to 56.06\% and reduces token cost by 68.9\% (5,382 vs.\ 17,300).

\paragraph{Gains across models and tasks.}
RAPS leads both metrics among W4A4 methods on all six tasks for GLM-4.7-Flash.
On LiveCodeBench, RAPS has the highest accuracy and lowest token cost among W4A4 methods for all four models.
RAPS also remains effective under sampling, with detailed results reported in Appendix~\ref{app:sampling}.

A more detailed analysis of reasoning trajectories is provided in Appendix~\ref{app:termination-outcomes}.
RAPS thus improves answer quality and generation efficiency across model families and tasks.

\begin{table}[!t]
\centering
\begingroup
\fontsize{9}{10.5}\selectfont
\setlength{\tabcolsep}{2.5pt}
\renewcommand{\arraystretch}{1.14}
\begin{tabular*}{\columnwidth}{@{\extracolsep{\fill}}lrrr@{}}
\toprule
\rowcolor{resultgroup}
Model & Full & Gap only & Shuffled \\
\midrule
Qwen3.5-27B & \textbf{0.952} & \underline{0.876} & $0.768\pm0.016$ \\
Qwen3.5-35B-A3B & \textbf{0.936} & \underline{0.891} & $0.738\pm0.017$ \\
GLM-4.7-Flash & \textbf{0.955} & \underline{0.812} & $0.726\pm0.024$ \\
Ministral-3-14B & \textbf{0.890} & \underline{0.802} & $0.760\pm0.011$ \\
\bottomrule
\end{tabular*}
\endgroup
\captionsetup{skip=6pt}
\caption{AUROC ($\uparrow$) for the risk-estimator input ablation.
Full uses the question hidden state and probe interval.
Shuffled reports mean $\pm$ SD over 100 permutations.
Bold and underline mark the best and second-best results within each model.
}
\label{tab:ablation-risk-inputs}
\end{table}

\subsection{Adaptive versus Fixed Probe Intervals}
\label{sec:ablation-intervals}
Figure~\ref{fig:ablation-adaptive} compares RAPS with 16 fixed intervals (500--8,000 tokens) using the same two-answer agreement rule.
Across three model families, we equally average accuracy and tokens over GSM8K, MATH-500, MMLU-Pro, GPQA, and AIME.
Fixed baselines share one interval across questions.
RAPS matches spacing to each question's predicted risk, checking sooner when short intervals meet the threshold and allowing more reasoning otherwise.

As fixed intervals grow, accuracy plateaus while token cost rises.
RAPS retains high accuracy with 21.0\%, 35.4\%, and 40.9\% fewer total tokens than fixed 8k for Qwen, GLM, and Ministral, respectively.
At comparable cost, GLM gains 1.24 percentage points over fixed 4k with 4.3\% fewer tokens.
Ministral likewise gains 1.15 points over fixed 3k with slightly fewer tokens.
Thus, matching intervals to individual questions sustains high accuracy while reducing generation cost.

\subsection{Question Information in Risk Estimation}
\label{sec:ablation-risk-inputs}
We evaluate whether question hidden states improve answer-loss risk discrimination beyond the probe interval alone.
For each GPTQ W4A4 model, we construct an evaluation set of questions answered correctly by full generation across five benchmarks and measure answer losses under each of the 16 candidate intervals.
We compare the frozen full estimator with a \emph{gap-only} counterpart trained on the same calibration data using the same procedure, and a \emph{shuffled} control that permutes complete 16-interval prediction vectors across questions within each model's pooled evaluation set.
The permutation preserves labels and interval positions while disrupting the correspondence between questions and risk scores.
We report AUROC over pairs of questions and intervals, with the mean and standard deviation over 100 permutations for the shuffled control.

The full estimator achieves the highest AUROC on all four models, exceeding the gap-only counterpart by 0.045--0.143 (Table~\ref{tab:ablation-risk-inputs}).
The AUROC drop after shuffling indicates that the estimator uses question features to distinguish stopping risk beyond what interval length alone provides.

\begin{figure}[!t]
\centering
\includegraphics[width=\columnwidth]{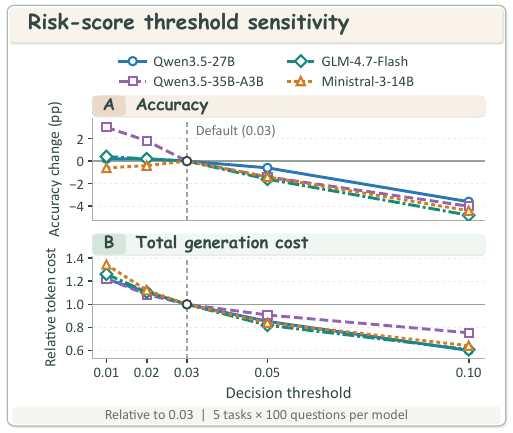}
\caption{Sensitivity relative to the default $\epsilon=0.03$ for each model.
(A) Accuracy at $\epsilon$ minus accuracy at $\epsilon=0.03$, in percentage points.
Negative values indicate lower accuracy.
(B) Mean total generated tokens at $\epsilon$ divided by those at $\epsilon=0.03$, including probe outputs.
Values below $1$ indicate lower token cost than the default setting for the same model.
}
\label{fig:threshold-sensitivity}
\end{figure}

\subsection{Risk Threshold Sensitivity}
\label{sec:threshold-sensitivity}
We vary $\epsilon\in\{0.01,0.02,0.03,0.05,0.10\}$ while keeping the risk estimator, reasoning trajectories, candidate intervals, and stopping rule fixed.
Each model is evaluated on 100 questions from each of the five benchmarks in Section~\ref{sec:ablation-intervals}, yielding 500 questions with equal task weights.

Figure~\ref{fig:threshold-sensitivity} shows that larger thresholds reduce generation cost, with model-dependent changes in accuracy.
Moving from 0.01 to 0.03 reduces total tokens by 17.9\% for Qwen3.5-27B and 20.7\% for GLM-4.7-Flash, with accuracy decreases of 0.2 and 0.4 percentage points, respectively.
Ministral gains 0.6 percentage points while using 25.6\% fewer tokens over the same threshold change.
Qwen3.5-35B-A3B exhibits greater accuracy sensitivity, losing 3.0 percentage points from 0.01 to 0.03.
Increasing the threshold from 0.03 to 0.10 yields a further 24.7--40.0\% token reduction across models, alongside accuracy decreases of 3.6--4.8 percentage points.
The threshold controls the trade-off between accuracy and cost, with $\epsilon=0.03$ retaining much of the accuracy at lower cost for Qwen3.5-27B, GLM-4.7-Flash, and Ministral.

\begin{figure}[!t]
\centering
\includegraphics[width=\columnwidth]{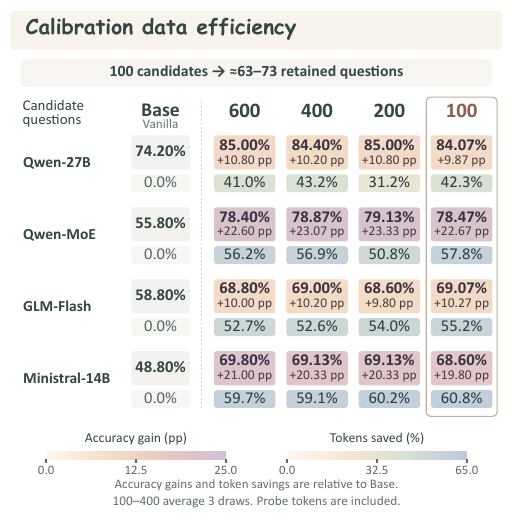}
\caption{Calibration-size ablation with Vanilla inference as Base.
Upper cells show accuracy and its gain over Base in percentage points, while lower cells show total token savings including probe outputs.
Colors encode accuracy gains above and token savings below.
}
\label{fig:calibration-scale}
\end{figure}

\subsection{Calibration Data Efficiency}
\label{sec:calibration-scale}
We draw source-stratified subsets of 100, 200, and 400 questions from the 600-candidate calibration pool, retain questions answered correctly by full generation, and average three draws per size.
We fix the labeling and training procedures, $\epsilon=0.03$, and the stopping rule, and evaluate all settings on the same 500 questions, with 100 from each of five benchmarks.
Figure~\ref{fig:calibration-scale} reports accuracy gains and token savings relative to Base (Vanilla).
With only 100 candidates, approximately 63--73 questions remain for training across models.
Relative to Base, this setting improves accuracy by 9.87--22.67 percentage points and reduces total generated tokens by 42.3--60.8\%, including probe outputs.
The accuracy gap from the 600-question setting stays within 1.2 percentage points across all four models, showing that RAPS remains effective with limited calibration data.

\begin{table}[!t]
\centering
\begingroup
\definecolor{latencyhighlight}{RGB}{235,245,239}
\definecolor{latencyink}{RGB}{36,91,80}
\fontsize{9}{11}\selectfont
\setlength{\tabcolsep}{2pt}
\renewcommand{\arraystretch}{1.22}
\begin{tabularx}{\columnwidth}{@{}l*{5}{>{\centering\arraybackslash}X}@{}}
\toprule
\rowcolor{resultgroup}
Method & GSM8K & MATH & MMLU & GPQA & AIME \\
\midrule
Vanilla & 1.00 & 1.00 & 1.00 & 1.00 & 1.00 \\
DEER & 1.24 & 1.37 & 1.03 & 0.94 & \underline{1.06} \\
TRACE & 1.93 & 1.29 & \underline{1.87} & \underline{1.24} & 1.04 \\
RCPD & \underline{2.17} & \underline{1.53} & 1.79 & 0.98 & 0.88 \\
OT-Penalty & 1.31 & 1.11 & 1.48 & 1.22 & 0.98 \\
\midrule
\rowcolor{latencyhighlight}
\textcolor{latencyink}{\textbf{RAPS}} & \textcolor{latencyink}{\textbf{2.87}} & \textcolor{latencyink}{\textbf{1.61}} & \textcolor{latencyink}{\textbf{3.61}} & \textcolor{latencyink}{\textbf{2.11}} & \textcolor{latencyink}{\textbf{1.20}} \\
\bottomrule
\end{tabularx}
\endgroup
\captionsetup{skip=5pt}
\caption{Inference speedup ($\times$, higher is better) for GPTQ W4A4 Qwen3.5-27B, measured as Vanilla time divided by method time.
MATH, MMLU, and AIME denote MATH-500, MMLU-Pro, and AIME 2023--2026, respectively.
For each benchmark, bold and underline mark the best and second-best speedups.
}
\label{tab:inference-latency}
\end{table}

\subsection{Inference Time}
\label{sec:inference-latency}
Table~\ref{tab:inference-latency} reports inference speedup over Vanilla for Qwen3.5-27B with GPTQ W4A4 across five benchmarks.
RAPS is the fastest method on every benchmark, achieving $1.20\times$--$3.61\times$ speedup over Vanilla and an equal-weight mean latency reduction of 48.8\% across benchmarks.
Speedups exceed $2\times$ on GSM8K, MMLU-Pro, and GPQA, covering both mathematical reasoning and knowledge-intensive tasks.
It also reduces latency by 4.4--48.2\% relative to the fastest competing method on each benchmark, translating token savings into faster inference.

\section{Conclusion}
\label{sec:conclusion}
Low-bit quantization accelerates decoding, yet longer trajectories can erode these gains.
We found that answers often stabilize early, while the reliability of this signal depends on probe spacing.
We therefore proposed RAPS to select intervals from question-specific risk and stop after two consecutive matching probe answers.
GPTQ W4A4 experiments show higher accuracy and 50.8\% lower token cost on average than Vanilla, including all probe outputs.
Adaptive verification thereby converts early answer stability into savings beyond faster decoding.

\clearpage
\section*{Limitations}
Although our evaluation includes code generation, where valid solutions can take different forms, the tested tasks still provide verifiable correctness criteria.
For more open-ended tasks such as dialogue and long-form writing, agreement between intermediate responses may not fully capture answer quality, and suitable consistency criteria remain to be explored.
RAPS also keeps the selected interval fixed throughout each question, leaving adaptation to the evolving reasoning state as a direction for future work.

\bibliography{custom}

\clearpage
\setlength{\textfloatsep}{\rapssavedtextfloatsep}
\setlength{\dbltextfloatsep}{\rapssaveddbltextfloatsep}

\onecolumn
\appendix

\section{Measurement Details}
\label{app:figure-measurement}

\paragraph{Quantization configuration.}
Our W4A4 experiments use the MXFP4 numerical format for weight and activation quantization.
Here, W4 and A4 denote 4-bit weight and activation values, respectively.
We apply GPTQ or AWQ for weight quantization and quantize activations during inference.
Within each quantization setting, Vanilla and the compared reasoning methods use the same quantized model, allowing us to compare their answer quality and generation cost.

\paragraph{Answer probes.}
For mathematics and multiple-choice tasks, each probe appends this instruction to a separate copy of the question and reasoning prefix.
\begin{quote}
\small\ttfamily
</think>\par
Based on the reasoning so far, provide the final answer now.\par
\normalfont\itshape [Task-specific format instruction]
\end{quote}
The thinking terminator follows the model's native format, with \texttt{[/THINK]} used for Ministral.
Probes use greedy decoding with the following output-format constraints.
\begin{center}
\small
\renewcommand{\arraystretch}{1.12}
\begin{tabularx}{\linewidth}{@{}lX@{}}
\toprule
Task & Format instruction \\
\midrule
GSM8K & \texttt{Do not continue reasoning. Output exactly one line in the format ANSWER: NUMBER.} \\
MATH-500, AIME & \texttt{Do not continue reasoning. Output exactly one line in the format \textasciigrave ANSWER: expression\textasciigrave.} \\
GPQA & \texttt{Do not continue reasoning. Output exactly one line in the format \textasciigrave Answer: LETTER\textasciigrave.} \\
MMLU-Pro & \texttt{Output only one line in the format \textasciigrave Answer: LETTER\textasciigrave.} \\
\bottomrule
\end{tabularx}
\end{center}
We extract and normalize the answers for comparison and submit the latest short answer when two consecutive valid probes agree.

\paragraph{Generation budgets and validity.}
Output limits are 96 tokens for short answers, 64 for code plans, 16 for equivalence judgments, and 4,096 for final code.
All requests share a 32,768-token context limit, including the question, reasoning prefix, appended instructions, and requested output.
Valid answers and plans must be nonempty, correctly formatted, and complete without budget truncation.
Invalid probes reset the agreement count, and reasoning continues without increasing the probe budget.
Probe outputs are not written back into the main reasoning trajectory.

\paragraph{Code probes.}
For LiveCodeBench, probes request a concise solution plan with the fields \texttt{ALGORITHM}, \texttt{KEY\_IDEA}, and \texttt{COMPLEXITY}, without generating code.
The target reasoning model greedily compares consecutive valid plans by algorithm, key invariants, and asymptotic complexity, ignoring wording and equivalent implementation details.
Judgments must be \texttt{EQUIVALENT} or \texttt{DIFFERENT}, with only a complete, correctly formatted \texttt{EQUIVALENT} triggering code generation.
The final request closes thinking at the current main prefix and requests only a complete Python solution in one fenced code block.

\paragraph{Quantization and answer stability (Figure~\ref{fig:intro-ab}).}
Panel A uses the Vanilla token averages from Table~\ref{tab:main-gptq} under greedy decoding, with 198 GPQA and 500 MATH questions per model.
Both tasks share a zero-based linear token scale.
Panel B measures retrospective agreement at 50\%, 60\%, 70\%, 80\%, and 90\% of full output length.

\paragraph{Probe intervals (Figure~\ref{fig:probe-interval}).}
Both panels use Qwen3.5-27B W4A4 with greedy main reasoning.
Panel A shows ten sentence-end probes agreeing on an incorrect answer within 123 tokens and a later diagnostic probe returning the correct answer after further reasoning.
Fractions show the number of early-stop answer losses divided by the number of full-generation-correct questions.
Panel B evaluates fixed intervals of 500, 1,000, 2,000, 4,000, 8,000, and 16,000 tokens using two-answer agreement, and displays the first three intervals.
Each example in Panel B shows final-answer correctness and total generated tokens, including discarded probe outputs.

\clearpage
\paragraph{Probe-interval ablation (Figure~\ref{fig:ablation-adaptive}).}
For a fair comparison of adaptive and fixed intervals, we probe the same set of Vanilla trajectories at the positions specified by each schedule, using the same two-answer agreement rule.
Probes obtain answers in separate branches without writing outputs back to the main trajectory, so each strategy can determine its stopping point from shared reasoning content.
This preserves each strategy's scheduling and stopping mechanisms while controlling for trajectory differences, allowing accuracy and token cost to more directly reflect the effect of interval selection.

\paragraph{Risk-estimator training.}
We train a separate risk estimator for each model and quantization setting using full-batch L-BFGS-B on CPU, with at most 3,000 iterations per fit and the constraint $\alpha\geq0$.
The objective in Equation~\ref{eq:risk-loss} combines mean binary cross-entropy with $\frac{\lambda}{2}\|\mathbf w\|_2^2$, regularizing only the readout weights $\mathbf w$.
We select $\lambda\in\{10^{-4},10^{-3},10^{-2}\}$ by question-level three-fold cross-validation within the training set, choosing the value with the lowest validation BCE.
All interval labels for a question remain in the same fold.
The selected value is then used to fit the estimator on all retained calibration questions.
All four models select $\lambda=10^{-4}$ under both GPTQ and AWQ.

\paragraph{Interval feature.}
In the implementation, we use $\log_2(g/g_0)$ with $g_0=500$ tokens, the smallest candidate interval.
This sets the interval feature to zero at 500 tokens and to one at 1,000 tokens.
Equation~\ref{eq:probe-risk} absorbs the constant $\alpha\log_2 g_0$ into the bias $b$, so both forms give the same risk scores and interval choices.

\paragraph{Fitting cost.}
CPU optimization and model selection take 0.44--0.99 seconds across the four GPTQ models (Table~\ref{tab:risk-estimator-training-cost}).
These measurements include three-fold cross-validation for all three regularization candidates, final fitting, and minor validation and result-saving overhead.
Calibration trajectory generation, probe-label construction, and hidden-state extraction are outside this timing window.

\begin{table}[!htbp]
\centering
\begingroup
\small
\setlength{\tabcolsep}{6pt}
\renewcommand{\arraystretch}{1.18}
\begin{tabular*}{0.86\textwidth}{@{\extracolsep{\fill}}lrr@{}}
\toprule
\rowcolor{resultgroup}
Model & Training questions & CPU time (s) \\
\midrule
Qwen3.5-27B & 435 & 0.99 \\
Qwen3.5-35B-A3B & 389 & 0.54 \\
GLM-4.7-Flash & 405 & 0.44 \\
Ministral-14B & 424 & 0.76 \\
\bottomrule
\end{tabular*}
\endgroup
\caption{Risk-estimator training under GPTQ W4A4.
Question counts refer to retained correct calibration examples, and CPU time includes cross-validation and final fitting.
}
\label{tab:risk-estimator-training-cost}
\end{table}

\paragraph{Inference time (Table~\ref{tab:inference-latency}).}
We report measured mean per-question inference time for Qwen3.5-27B with GPTQ W4A4 on GSM8K, MATH-500, MMLU-Pro, GPQA, and AIME23--26.
Speedup is the Vanilla mean time divided by each method's mean time on the same benchmark.
For each benchmark, the latency reduction is the difference between Vanilla and RAPS mean times divided by the Vanilla mean time.
The overall reduction averages these percentages with equal weight across benchmarks.

\clearpage
\section{Additional AWQ Results}
\label{app:awq-results}

\paragraph{Evaluation across quantization methods.}
We use AWQ to examine whether the gains observed with GPTQ also hold under another quantization method.
The same four models and six benchmarks cover short mathematical reasoning, knowledge questions, competition mathematics, and code generation.
Total token counts include the cost of both main generation and probing.

Table~\ref{tab:main-awq} reports the 24 AWQ combinations of models and tasks under the same evaluation and token-accounting protocol as the GPTQ experiments.
RAPS achieves the highest accuracy in 17 configurations, including ties, and the lowest token cost in 21.
Relative to Vanilla, it reduces token cost in all 24 configurations and improves accuracy in 21.
For Ministral, RAPS improves accuracy and reduces tokens on GSM8K, MMLU-Pro, and GPQA.
On MATH, AIME, and LCB, it reduces tokens with lower accuracy than Vanilla.

\begin{table}[!htbp]
\centering
\begingroup
\fontsize{8.3}{10}\selectfont
\setlength{\tabcolsep}{2pt}
\renewcommand{\arraystretch}{1.08}
\begin{tabular*}{\textwidth}{@{\extracolsep{\fill}}l*{6}{rr}@{}}
\toprule
Method & \multicolumn{2}{c}{GSM8K} & \multicolumn{2}{c}{MATH} & \multicolumn{2}{c}{MMLU-Pro} & \multicolumn{2}{c}{GPQA} & \multicolumn{2}{c}{AIME23--26} & \multicolumn{2}{c}{LCB} \\
\cmidrule(lr){2-3}\cmidrule(lr){4-5}\cmidrule(lr){6-7}\cmidrule(lr){8-9}\cmidrule(lr){10-11}\cmidrule(l){12-13}
 & Acc.$\uparrow$ & Tok.$\downarrow$ & Acc.$\uparrow$ & Tok.$\downarrow$ & Acc.$\uparrow$ & Tok.$\downarrow$ & Acc.$\uparrow$ & Tok.$\downarrow$ & Acc.$\uparrow$ & Tok.$\downarrow$ & Acc.$\uparrow$ & Tok.$\downarrow$ \\
\midrule
\rowcolor{resultgroup}
\multicolumn{13}{l}{\strut\textbf{Qwen3.5-27B}} \\
Vanilla & 94.39 & 2,206 & 87.60 & 7,590 & 77.00 & 6,238 & 77.27 & 8,935 & 60.00 & 17,860 & 31.43 & 26,713 \\
DEER & 95.83 & 1,713 & 92.60 & 5,830 & 79.67 & 5,091 & 77.27 & 8,716 & 63.33 & 18,117 & 35.43 & 23,794 \\
TRACE & \underline{96.59} & 1,614 & 89.20 & 6,472 & \underline{80.67} & 4,377 & \textbf{79.80} & \underline{8,164} & 60.00 & 18,116 & \multicolumn{2}{c}{N/A} \\
RCPD & \textbf{96.66} & \underline{1,213} & \underline{94.80} & \textbf{5,016} & \underline{80.67} & \underline{3,808} & 78.79 & 8,437 & 62.50 & \underline{17,282} & \underline{38.29} & \underline{23,079} \\
OT-Penalty & 95.53 & 1,843 & 86.00 & 7,858 & 77.67 & 5,025 & 75.25 & 8,689 & \underline{64.17} & 17,822 & 34.29 & 26,878 \\
\textbf{RAPS (Ours)} & 96.44 & \textbf{1,010} & \textbf{97.20} & \underline{5,681} & \textbf{82.00} & \textbf{2,916} & \underline{79.29} & \textbf{5,649} & \textbf{67.50} & \textbf{15,119} & \textbf{45.14} & \textbf{20,969} \\
\addlinespace[3pt]
\rowcolor{resultgroup}
\multicolumn{13}{l}{\strut\textbf{Qwen3.5-35B-A3B}} \\
Vanilla & 74.07 & 9,539 & 64.40 & 16,176 & 62.00 & 12,722 & 60.10 & 15,337 & 44.17 & 26,347 & 16.57 & 30,659 \\
DEER & 83.85 & 6,202 & 74.20 & 12,300 & 60.67 & 12,367 & 62.63 & 14,354 & 45.00 & 25,275 & 21.14 & 27,952 \\
TRACE & \underline{94.24} & \underline{3,087} & 79.00 & 11,240 & \textbf{79.33} & \underline{6,116} & \underline{68.69} & \underline{10,722} & \textbf{60.83} & \underline{22,538} & \multicolumn{2}{c}{N/A} \\
RCPD & 92.34 & 3,826 & \underline{89.40} & \textbf{9,129} & \underline{74.00} & 8,506 & 66.67 & 13,579 & 51.67 & 25,300 & \underline{27.43} & \underline{27,071} \\
OT-Penalty & 79.61 & 7,491 & 63.20 & 16,430 & 69.33 & 9,658 & 67.68 & 12,462 & 45.83 & 25,592 & 21.14 & 29,516 \\
\textbf{RAPS (Ours)} & \textbf{95.91} & \textbf{1,074} & \textbf{92.20} & \underline{9,181} & 71.33 & \textbf{1,391} & \textbf{69.19} & \textbf{2,457} & \underline{60.00} & \textbf{20,359} & \textbf{32.57} & \textbf{24,750} \\
\addlinespace[3pt]
\rowcolor{resultgroup}
\multicolumn{13}{l}{\strut\textbf{GLM-4.7-Flash}} \\
Vanilla & 85.44 & 3,668 & 77.20 & 8,376 & 50.33 & 14,200 & 19.70 & 25,645 & 25.00 & 26,152 & 21.71 & 25,532 \\
DEER & 83.85 & 3,715 & 76.40 & 8,478 & 49.00 & 14,519 & 23.74 & 23,998 & 24.17 & 25,401 & 21.14 & 25,451 \\
TRACE & 84.46 & 3,151 & 80.80 & \underline{5,947} & \underline{54.00} & \underline{10,665} & \underline{34.34} & \underline{17,465} & \underline{30.83} & \underline{20,474} & \multicolumn{2}{c}{N/A} \\
RCPD & \underline{86.35} & \underline{2,770} & 79.60 & 7,998 & 50.33 & 13,196 & 23.74 & 23,733 & 22.50 & 26,821 & 21.14 & 25,520 \\
OT-Penalty & 84.76 & 3,324 & \underline{82.40} & 5,960 & 50.67 & 11,877 & 29.29 & 21,564 & 24.17 & 25,441 & \underline{22.86} & \underline{24,499} \\
\textbf{RAPS (Ours)} & \textbf{88.32} & \textbf{967} & \textbf{88.00} & \textbf{3,920} & \textbf{62.67} & \textbf{3,141} & \textbf{50.00} & \textbf{4,840} & \textbf{32.50} & \textbf{17,671} & \textbf{24.57} & \textbf{19,983} \\
\addlinespace[3pt]
\rowcolor{resultgroup}
\multicolumn{13}{l}{\strut\textbf{Ministral-3-14B-Reasoning-2512}} \\
Vanilla & 44.50 & 18,270 & \underline{89.00} & 7,009 & 24.67 & 23,759 & 24.75 & 23,002 & \underline{44.17} & 22,866 & 31.43 & 23,708 \\
DEER & 49.43 & 16,780 & 88.20 & 6,775 & 28.33 & 22,801 & 30.81 & 23,020 & 43.33 & 23,880 & \underline{34.29} & \underline{22,564} \\
TRACE & \underline{89.01} & \underline{3,631} & \textbf{90.40} & \underline{6,209} & \underline{58.00} & \underline{9,414} & \underline{43.94} & \underline{13,616} & 42.50 & \underline{19,977} & \multicolumn{2}{c}{N/A} \\
RCPD & 62.85 & 14,161 & \textbf{90.40} & 6,803 & 30.00 & 22,882 & 32.83 & 21,664 & \underline{44.17} & 23,639 & 29.71 & 23,651 \\
OT-Penalty & 54.06 & 15,262 & 88.40 & 6,777 & 28.33 & 22,786 & 29.29 & 21,455 & \textbf{47.50} & 22,488 & \textbf{36.00} & \textbf{22,383} \\
\textbf{RAPS (Ours)} & \textbf{93.56} & \textbf{3,252} & 87.60 & \textbf{6,005} & \textbf{66.67} & \textbf{5,980} & \textbf{47.98} & \textbf{7,925} & 43.33 & \textbf{19,752} & 30.29 & 23,425 \\
\bottomrule
\end{tabular*}
\endgroup
\caption{AWQ W4A4 results with greedy main reasoning.
Acc. denotes accuracy (\%).
Tok. denotes mean generated tokens per question, including probe outputs.
\textbf{Bold} and \underline{underline} mark the best and second-best distinct values for each model and task, including ties.
N/A denotes unavailable results.
}
\label{tab:main-awq}
\end{table}

\paragraph{Accuracy and generation cost.}
The clearest joint gains occur in settings where Vanilla produces long outputs with low task accuracy.
For example, on GLM GPQA, RAPS raises accuracy from 19.70\% to 50.00\% while reducing mean tokens from 25,645 to 4,840.
On Qwen MoE GSM8K, accuracy rises from 74.07\% to 95.91\%, accompanied by a reduction from 9,539 to 1,074 tokens.
In both examples, stopping earlier improves the chance of submitting a correct answer while reducing generation.
The balance differs on Ministral mathematics and code tasks, where the token reduction comes with a small decrease in accuracy.

\clearpage
\section{Termination States and Answer Outcomes}
\label{app:termination-outcomes}
We examine how effectively the compared methods stop prolonged reasoning before budget exhaustion under quantization.
The tables report termination states and answer correctness for the GPTQ, AWQ, and BF16 main-experiment outputs.

\begin{table}[!htbp]
\centering
\begingroup
\definecolor{termraps}{RGB}{241,241,241}
\fontsize{9}{10.5}\selectfont
\setlength{\tabcolsep}{2.3pt}
\renewcommand{\arraystretch}{1.06}
\begin{tabularx}{\textwidth}{@{}ll*{10}{>{\raggedleft\arraybackslash}X}@{}}
\toprule
 & & \multicolumn{5}{c}{\textbf{Qwen3.5-27B}} & \multicolumn{5}{c}{\textbf{Qwen3.5-35B-A3B}} \\
\cmidrule(lr){3-7}\cmidrule(l){8-12}
 & & \multicolumn{2}{c}{Completed} & \multicolumn{2}{c}{At limit} & & \multicolumn{2}{c}{Completed} & \multicolumn{2}{c}{At limit} & \\
\cmidrule(lr){3-4}\cmidrule(lr){5-6}\cmidrule(lr){8-9}\cmidrule(lr){10-11}
Task & Method & Correct & Wrong & Correct & Wrong & \shortstack{No\\final} & Correct & Wrong & Correct & Wrong & \shortstack{No\\final} \\
\midrule
GSM8K & Vanilla & 1217 & 33 & 0 & 69 & 68 & 1031 & 21 & 12 & 255 & 250 \\
 & DEER & 1244 & 36 & 0 & 39 & 39 & 1102 & 38 & 0 & 179 & 179 \\
 & TRACE & 1271 & 47 & 0 & 1 & 1 & 1240 & 68 & 0 & 11 & 11 \\
 & RCPD & 1274 & 42 & 0 & 3 & 3 & 1213 & 38 & 5 & 63 & 60 \\
 & OT-Penalty & 1222 & 43 & 0 & 54 & 53 & 1077 & 29 & 4 & 209 & 207 \\
\rowcolor{termraps}
 & \textbf{RAPS} & 1273 & 46 & 0 & 0 & 0 & 1264 & 55 & 0 & 0 & 0 \\
\midrule
MATH-500 & Vanilla & 399 & 1 & 0 & 100 & 100 & 248 & 2 & 0 & 250 & 250 \\
 & DEER & 443 & 10 & 0 & 47 & 47 & 357 & 13 & 0 & 130 & 130 \\
 & TRACE & 433 & 30 & 0 & 37 & 37 & 390 & 62 & 1 & 47 & 47 \\
 & RCPD & 467 & 4 & 0 & 29 & 28 & 409 & 1 & 1 & 89 & 85 \\
 & OT-Penalty & 416 & 4 & 0 & 80 & 80 & 261 & 4 & 0 & 235 & 235 \\
\rowcolor{termraps}
 & \textbf{RAPS} & 474 & 12 & 1 & 13 & 13 & 468 & 11 & 1 & 20 & 20 \\
\midrule
AIME23--26 & Vanilla & 69 & 4 & 0 & 47 & 46 & 46 & 2 & 1 & 71 & 70 \\
 & DEER & 65 & 6 & 0 & 49 & 49 & 55 & 1 & 0 & 64 & 64 \\
 & TRACE & 83 & 10 & 0 & 27 & 27 & 69 & 5 & 0 & 46 & 46 \\
 & RCPD & 66 & 11 & 0 & 43 & 41 & 52 & 1 & 0 & 67 & 58 \\
 & OT-Penalty & 68 & 8 & 0 & 44 & 44 & 43 & 0 & 1 & 76 & 76 \\
\rowcolor{termraps}
 & \textbf{RAPS} & 83 & 27 & 0 & 10 & 10 & 75 & 24 & 0 & 21 & 20 \\
\bottomrule
\end{tabularx}
\endgroup
\par\vspace{7pt}
\begingroup
\definecolor{termraps}{RGB}{241,241,241}
\fontsize{9}{10.5}\selectfont
\setlength{\tabcolsep}{2.3pt}
\renewcommand{\arraystretch}{1.06}
\begin{tabularx}{\textwidth}{@{}ll*{10}{>{\raggedleft\arraybackslash}X}@{}}
\toprule
 & & \multicolumn{5}{c}{\textbf{GLM-4.7-Flash}} & \multicolumn{5}{c}{\textbf{Ministral-3-14B}} \\
\cmidrule(lr){3-7}\cmidrule(l){8-12}
 & & \multicolumn{2}{c}{Completed} & \multicolumn{2}{c}{At limit} & & \multicolumn{2}{c}{Completed} & \multicolumn{2}{c}{At limit} & \\
\cmidrule(lr){3-4}\cmidrule(lr){5-6}\cmidrule(lr){8-9}\cmidrule(lr){10-11}
Task & Method & Correct & Wrong & Correct & Wrong & \shortstack{No\\final} & Correct & Wrong & Correct & Wrong & \shortstack{No\\final} \\
\midrule
GSM8K & Vanilla & 1138 & 77 & 0 & 104 & 104 & 746 & 21 & 0 & 552 & 552 \\
 & DEER & 1143 & 84 & 0 & 92 & 92 & 753 & 21 & 0 & 545 & 545 \\
 & TRACE & 1163 & 94 & 0 & 62 & 62 & 1212 & 93 & 0 & 14 & 14 \\
 & RCPD & 1179 & 103 & 0 & 37 & 34 & 880 & 35 & 4 & 400 & 393 \\
 & OT-Penalty & 1171 & 78 & 0 & 70 & 70 & 825 & 24 & 0 & 470 & 469 \\
\rowcolor{termraps}
 & \textbf{RAPS} & 1188 & 131 & 0 & 0 & 0 & 1247 & 70 & 1 & 1 & 1 \\
\midrule
MATH-500 & Vanilla & 412 & 11 & 0 & 77 & 77 & 445 & 17 & 0 & 38 & 36 \\
 & DEER & 419 & 15 & 0 & 66 & 66 & 448 & 21 & 0 & 31 & 31 \\
 & TRACE & 413 & 43 & 0 & 44 & 43 & 456 & 18 & 0 & 26 & 26 \\
 & RCPD & 416 & 12 & 0 & 72 & 70 & 452 & 16 & 0 & 32 & 31 \\
 & OT-Penalty & 430 & 10 & 0 & 60 & 59 & 456 & 14 & 0 & 30 & 29 \\
\rowcolor{termraps}
 & \textbf{RAPS} & 449 & 45 & 0 & 6 & 6 & 472 & 24 & 0 & 4 & 3 \\
\midrule
AIME23--26 & Vanilla & 37 & 3 & 0 & 80 & 80 & 50 & 12 & 0 & 58 & 57 \\
 & DEER & 38 & 1 & 0 & 81 & 81 & 58 & 13 & 0 & 49 & 49 \\
 & TRACE & 44 & 22 & 0 & 54 & 54 & 52 & 16 & 0 & 52 & 52 \\
 & RCPD & 35 & 4 & 0 & 81 & 80 & 58 & 7 & 0 & 55 & 54 \\
 & OT-Penalty & 35 & 8 & 0 & 77 & 76 & 51 & 15 & 0 & 54 & 50 \\
\rowcolor{termraps}
 & \textbf{RAPS} & 51 & 50 & 0 & 19 & 19 & 55 & 42 & 0 & 23 & 20 \\
\bottomrule
\end{tabularx}
\endgroup
\captionsetup{skip=7pt}
\caption{Termination and answer outcomes on GSM8K, MATH-500, and AIME 2023--2026 under GPTQ W4A4 greedy decoding.
All values are question counts.
Completed includes natural endings and answers submitted by a stopping rule, and At limit denotes outputs that exhaust the generation or context budget.
No final is the subset of At limit Wrong with no submitted final text.
The two Correct columns sum to the correct-answer count in the main results, and gray rows highlight RAPS.
}
\label{tab:termination-gptq}
\end{table}

\clearpage
\begin{table}[!htbp]
\centering
\begingroup
\definecolor{termraps}{RGB}{241,241,241}
\fontsize{9}{10.5}\selectfont
\setlength{\tabcolsep}{2.3pt}
\renewcommand{\arraystretch}{1.06}
\begin{tabularx}{\textwidth}{@{}ll*{10}{>{\raggedleft\arraybackslash}X}@{}}
\toprule
 & & \multicolumn{5}{c}{\textbf{Qwen3.5-27B}} & \multicolumn{5}{c}{\textbf{Qwen3.5-35B-A3B}} \\
\cmidrule(lr){3-7}\cmidrule(l){8-12}
 & & \multicolumn{2}{c}{Completed} & \multicolumn{2}{c}{At limit} & & \multicolumn{2}{c}{Completed} & \multicolumn{2}{c}{At limit} & \\
\cmidrule(lr){3-4}\cmidrule(lr){5-6}\cmidrule(lr){8-9}\cmidrule(lr){10-11}
Task & Method & Correct & Wrong & Correct & Wrong & No final & Correct & Wrong & Correct & Wrong & No final \\
\midrule
MATH-500 & Vanilla & 438 & 9 & 0 & 53 & 53 & 322 & 1 & 0 & 177 & 177 \\
 & DEER & 463 & 7 & 0 & 30 & 30 & 371 & 10 & 0 & 119 & 119 \\
 & TRACE & 446 & 26 & 0 & 28 & 28 & 395 & 55 & 0 & 50 & 50 \\
 & RCPD & 474 & 6 & 0 & 20 & 19 & 447 & 6 & 0 & 47 & 42 \\
 & OT-Penalty & 430 & 11 & 0 & 59 & 59 & 316 & 3 & 0 & 181 & 180 \\
\rowcolor{termraps}
 & \textbf{RAPS} & 486 & 9 & 0 & 5 & 5 & 461 & 18 & 0 & 21 & 20 \\
\midrule
MMLU-Pro & Vanilla & 231 & 42 & 0 & 27 & 27 & 183 & 35 & 3 & 79 & 79 \\
 & DEER & 239 & 46 & 0 & 15 & 15 & 182 & 40 & 0 & 78 & 78 \\
 & TRACE & 242 & 54 & 0 & 4 & 4 & 238 & 54 & 0 & 8 & 8 \\
 & RCPD & 242 & 53 & 0 & 5 & 5 & 221 & 44 & 1 & 34 & 31 \\
 & OT-Penalty & 233 & 52 & 0 & 15 & 14 & 206 & 43 & 2 & 49 & 48 \\
\rowcolor{termraps}
 & \textbf{RAPS} & 246 & 54 & 0 & 0 & 0 & 214 & 86 & 0 & 0 & 0 \\
\midrule
GPQA & Vanilla & 153 & 24 & 0 & 21 & 21 & 118 & 18 & 1 & 61 & 61 \\
 & DEER & 153 & 26 & 0 & 19 & 19 & 124 & 23 & 0 & 51 & 51 \\
 & TRACE & 158 & 27 & 0 & 13 & 13 & 136 & 40 & 0 & 22 & 22 \\
 & RCPD & 155 & 24 & 1 & 18 & 14 & 132 & 20 & 0 & 46 & 42 \\
 & OT-Penalty & 149 & 28 & 0 & 21 & 21 & 134 & 26 & 0 & 38 & 38 \\
\rowcolor{termraps}
 & \textbf{RAPS} & 157 & 41 & 0 & 0 & 0 & 137 & 61 & 0 & 0 & 0 \\
\bottomrule
\end{tabularx}
\endgroup
\par\vspace{7pt}
\begingroup
\definecolor{termraps}{RGB}{241,241,241}
\fontsize{9}{10.5}\selectfont
\setlength{\tabcolsep}{2.3pt}
\renewcommand{\arraystretch}{1.06}
\begin{tabularx}{\textwidth}{@{}ll*{10}{>{\raggedleft\arraybackslash}X}@{}}
\toprule
 & & \multicolumn{5}{c}{\textbf{GLM-4.7-Flash}} & \multicolumn{5}{c}{\textbf{Ministral-3-14B}} \\
\cmidrule(lr){3-7}\cmidrule(l){8-12}
 & & \multicolumn{2}{c}{Completed} & \multicolumn{2}{c}{At limit} & & \multicolumn{2}{c}{Completed} & \multicolumn{2}{c}{At limit} & \\
\cmidrule(lr){3-4}\cmidrule(lr){5-6}\cmidrule(lr){8-9}\cmidrule(lr){10-11}
Task & Method & Correct & Wrong & Correct & Wrong & No final & Correct & Wrong & Correct & Wrong & No final \\
\midrule
MATH-500 & Vanilla & 386 & 17 & 0 & 97 & 97 & 445 & 18 & 0 & 37 & 36 \\
 & DEER & 382 & 17 & 0 & 101 & 101 & 441 & 20 & 0 & 39 & 39 \\
 & TRACE & 404 & 46 & 0 & 50 & 50 & 452 & 31 & 0 & 17 & 17 \\
 & RCPD & 397 & 10 & 1 & 92 & 91 & 452 & 15 & 0 & 33 & 31 \\
 & OT-Penalty & 412 & 22 & 0 & 66 & 66 & 442 & 19 & 0 & 39 & 39 \\
\rowcolor{termraps}
 & \textbf{RAPS} & 440 & 53 & 0 & 7 & 7 & 438 & 49 & 0 & 13 & 8 \\
\midrule
MMLU-Pro & Vanilla & 151 & 30 & 0 & 119 & 119 & 74 & 20 & 0 & 206 & 205 \\
 & DEER & 147 & 35 & 0 & 118 & 118 & 85 & 35 & 0 & 180 & 180 \\
 & TRACE & 162 & 64 & 0 & 74 & 74 & 174 & 86 & 0 & 40 & 39 \\
 & RCPD & 150 & 42 & 1 & 107 & 99 & 90 & 17 & 0 & 193 & 192 \\
 & OT-Penalty & 152 & 47 & 0 & 101 & 101 & 85 & 20 & 0 & 195 & 195 \\
\rowcolor{termraps}
 & \textbf{RAPS} & 188 & 111 & 0 & 1 & 0 & 200 & 100 & 0 & 0 & 0 \\
\midrule
GPQA & Vanilla & 39 & 9 & 0 & 150 & 150 & 49 & 23 & 0 & 126 & 125 \\
 & DEER & 47 & 15 & 0 & 136 & 136 & 61 & 33 & 0 & 104 & 104 \\
 & TRACE & 68 & 52 & 0 & 78 & 78 & 87 & 66 & 0 & 45 & 45 \\
 & RCPD & 47 & 16 & 0 & 135 & 118 & 65 & 25 & 0 & 108 & 104 \\
 & OT-Penalty & 58 & 19 & 0 & 121 & 121 & 58 & 24 & 0 & 116 & 116 \\
\rowcolor{termraps}
 & \textbf{RAPS} & 99 & 99 & 0 & 0 & 0 & 95 & 101 & 0 & 2 & 1 \\
\bottomrule
\end{tabularx}
\endgroup
\captionsetup{skip=7pt,font=small}
\caption{AWQ W4A4 termination and answer counts on MATH-500, MMLU-Pro, and GPQA, using the column definitions in Table~\ref{tab:termination-gptq}.
No final is a subset of At limit Wrong, and gray rows highlight RAPS.
}
\label{tab:termination-awq}
\end{table}

\clearpage
\paragraph{Effective stopping before budget exhaustion.}
Within each setting, all methods use the same evaluation questions, greedy decoding, and original generation budget.
Although the competing methods aim to shorten reasoning, many of their W4A4 trajectories still exhaust the budget without producing a correct answer.
This shows that their generation controls do not consistently prevent excessive reasoning in the quantized setting.
RAPS produces fewer budget-exhausted errors than every competing method in all 24 configurations shown in Tables~\ref{tab:termination-gptq} and~\ref{tab:termination-awq}.
Relative to TRACE, it reduces the total number of these errors from 850 to 166, a reduction of 80.5\%.

\paragraph{Shorter reasoning with higher accuracy.}
RAPS also substantially reduces total generated tokens.
For AWQ GLM-4.7-Flash on GPQA, RAPS cuts mean total tokens from TRACE's 17,465 to 4,840, a 72.3\% reduction including probe outputs (Table~\ref{tab:main-awq}).
In the same setting, budget-exhausted errors fall from 78 to zero and accuracy rises from 34.34\% to 50.00\%.
Across the 24 displayed configurations, RAPS achieves the highest accuracy in 19, including ties.
With equal weight assigned to each configuration, its mean accuracy exceeds each of DEER, TRACE, RCPD, and OT-Penalty by 4.60--13.05 percentage points.
RAPS thus provides more effective early stopping under quantization, reducing reasoning cost while improving overall answer accuracy.

\begin{table}[!htbp]
\centering
\begingroup
\fontsize{9}{11}\selectfont
\setlength{\tabcolsep}{5pt}
\renewcommand{\arraystretch}{1.10}
\begin{tabularx}{\textwidth}{@{}lXrrrrrr@{}}
\toprule
 & & & \multicolumn{2}{c}{Completed} & \multicolumn{2}{c}{Budget exhausted} & \\
\cmidrule(lr){4-5}\cmidrule(lr){6-7}
\rowcolor{resultgroup}
Model & Task & $n$ & Correct & Incorrect & Correct & Incorrect & No final \\
\midrule
Qwen3.5-27B & GSM8K & 1319 & 1274 & 42 & 0 & 3 & 3 \\
 & MATH-500 & 500 & 464 & 3 & 0 & 33 & 33 \\
 & MMLU-Pro & 300 & 248 & 49 & 0 & 3 & 3 \\
 & GPQA & 198 & 172 & 23 & 0 & 3 & 3 \\
 & AIME23--26 & 120 & 103 & 8 & 0 & 9 & 8 \\
\midrule
Qwen3.5-35B-A3B & GSM8K & 1319 & 1279 & 37 & 0 & 3 & 2 \\
 & MATH-500 & 500 & 477 & 1 & 0 & 22 & 21 \\
 & MMLU-Pro & 300 & 241 & 53 & 0 & 6 & 6 \\
 & GPQA & 198 & 164 & 26 & 0 & 8 & 8 \\
 & AIME23--26 & 120 & 97 & 6 & 0 & 17 & 17 \\
\midrule
GLM-4.7-Flash & MMLU-Pro & 300 & 190 & 39 & 0 & 71 & 71 \\
 & AIME23--26 & 120 & 69 & 3 & 0 & 48 & 47 \\
\midrule
Ministral-3-14B & GSM8K & 1319 & 812 & 29 & 0 & 478 & 478 \\
 & MATH-500 & 500 & 473 & 8 & 0 & 19 & 18 \\
 & MMLU-Pro & 300 & 71 & 17 & 0 & 212 & 212 \\
 & GPQA & 198 & 83 & 33 & 0 & 82 & 82 \\
 & AIME23--26 & 120 & 79 & 4 & 0 & 37 & 37 \\
\bottomrule
\end{tabularx}
\endgroup
\caption{Termination and answer outcomes for BF16 Vanilla under greedy decoding.
All entries are question counts using the same answer evaluation as the BF16 reference rows.
No final counts budget-exhausted incorrect outputs without submitted final text and is a subset of the preceding column.
}
\label{tab:termination-bf16}
\end{table}

\clearpage

\section{Comparison with Answer Consistency}
\label{app:early-stop}
\paragraph{Setup.}
We compare RAPS with AC10, an adaptation of the answer-consistency strategy of \citet{liu2025convergence} that checks at sentence boundaries and stops after ten consecutive valid probe answers agree.
RAPS instead checks at a learned interval for each question and requires two consecutive valid answers to agree.
We compare their accuracy and total generated tokens.

\begin{table}[!htbp]
\centering
\begingroup
\fontsize{9.5}{11.3}\selectfont
\setlength{\tabcolsep}{3pt}
\renewcommand{\arraystretch}{1.00}
\begin{tabular*}{\textwidth}{@{\extracolsep{\fill}}l*{8}{r}@{}}
\toprule
 & \multicolumn{4}{c}{GPTQ W4A4} & \multicolumn{4}{c}{AWQ W4A4} \\
\cmidrule(lr){2-5}\cmidrule(l){6-9}
Benchmark & \multicolumn{2}{c}{AC10} & \multicolumn{2}{c}{RAPS} & \multicolumn{2}{c}{AC10} & \multicolumn{2}{c}{RAPS} \\
\cmidrule(lr){2-3}\cmidrule(lr){4-5}\cmidrule(lr){6-7}\cmidrule(l){8-9}
 & Acc.$\uparrow$ & Tok.$\downarrow$ & Acc.$\uparrow$ & Tok.$\downarrow$ & Acc.$\uparrow$ & Tok.$\downarrow$ & Acc.$\uparrow$ & Tok.$\downarrow$ \\
\midrule
\rowcolor{resultgroup}
\multicolumn{9}{l}{\strut\textbf{Qwen3.5-27B}} \\
GSM8K & \underline{90.60} & \textbf{672} & \textbf{96.51} & \underline{1,254} & \underline{91.28} & \textbf{597} & \textbf{96.44} & \underline{1,010} \\
MATH-500 & \underline{82.60} & \textbf{4,867} & \textbf{95.00} & \underline{6,461} & \underline{79.60} & \textbf{1,475} & \textbf{97.20} & \underline{5,681} \\
MMLU-Pro & \underline{72.51} & \textbf{441} & \textbf{80.33} & \underline{2,773} & \underline{68.33} & \textbf{490} & \textbf{82.00} & \underline{2,916} \\
GPQA & \underline{56.06} & \textbf{566} & \textbf{81.82} & \underline{5,599} & \underline{57.58} & \textbf{637} & \textbf{79.29} & \underline{5,649} \\
AIME23--26 & \underline{46.67} & \underline{26,166} & \textbf{69.17} & \textbf{15,862} & \underline{31.67} & \textbf{9,932} & \textbf{67.50} & \underline{15,119} \\
\addlinespace[3pt]
\rowcolor{resultgroup}
\multicolumn{9}{l}{\strut\textbf{Qwen3.5-35B-A3B}} \\
GSM8K & \underline{92.65} & \textbf{625} & \textbf{95.83} & \underline{1,017} & \underline{91.21} & \textbf{673} & \textbf{95.91} & \underline{1,074} \\
MATH-500 & \underline{82.60} & \textbf{1,875} & \textbf{93.80} & \underline{9,351} & \underline{81.80} & \textbf{1,819} & \textbf{92.20} & \underline{9,181} \\
MMLU-Pro & \underline{63.00} & \textbf{511} & \textbf{77.00} & \underline{1,509} & \underline{64.00} & \textbf{533} & \textbf{71.33} & \underline{1,391} \\
GPQA & \underline{54.04} & \textbf{963} & \textbf{70.20} & \underline{4,114} & \underline{58.59} & \textbf{1,082} & \textbf{69.19} & \underline{2,457} \\
AIME23--26 & \underline{42.50} & \underline{20,681} & \textbf{62.50} & \textbf{20,344} & \underline{52.50} & \underline{25,282} & \textbf{60.00} & \textbf{20,359} \\
\addlinespace[3pt]
\rowcolor{resultgroup}
\multicolumn{9}{l}{\strut\textbf{GLM-4.7-Flash}} \\
GSM8K & \underline{85.75} & \textbf{621} & \textbf{90.07} & \underline{858} & \underline{81.96} & \textbf{608} & \textbf{88.32} & \underline{967} \\
MATH-500 & \underline{81.20} & \underline{3,848} & \textbf{89.80} & \textbf{3,841} & \underline{75.40} & \textbf{3,559} & \textbf{88.00} & \underline{3,920} \\
MMLU-Pro & \underline{53.67} & \textbf{1,007} & \textbf{67.67} & \underline{2,643} & \underline{50.67} & \textbf{603} & \textbf{62.67} & \underline{3,141} \\
GPQA & \underline{37.37} & \textbf{2,838} & \textbf{56.06} & \underline{5,382} & \underline{37.88} & \textbf{2,360} & \textbf{50.00} & \underline{4,840} \\
AIME23--26 & \underline{22.50} & \underline{23,917} & \textbf{42.50} & \textbf{17,625} & \multicolumn{2}{c}{N/A} & 32.50 & 17,671 \\
\addlinespace[3pt]
\rowcolor{resultgroup}
\multicolumn{9}{l}{\strut\textbf{Ministral-3-14B}} \\
GSM8K & \underline{90.30} & \textbf{900} & \textbf{94.62} & \underline{2,207} & \underline{88.48} & \textbf{1,156} & \textbf{93.56} & \underline{3,252} \\
MATH-500 & \underline{77.80} & \textbf{2,876} & \textbf{94.40} & \underline{5,554} & \underline{78.40} & \textbf{2,731} & \textbf{87.60} & \underline{6,005} \\
MMLU-Pro & \underline{49.33} & \textbf{877} & \textbf{66.67} & \underline{3,816} & \underline{52.67} & \textbf{1,082} & \textbf{66.67} & \underline{5,980} \\
GPQA & \underline{33.84} & \textbf{1,618} & \textbf{54.55} & \underline{5,358} & \underline{34.85} & \textbf{1,345} & \textbf{47.98} & \underline{7,925} \\
AIME23--26 & \underline{40.00} & \textbf{17,705} & \textbf{45.83} & \underline{19,372} & \underline{36.67} & \textbf{19,352} & \textbf{43.33} & \underline{19,752} \\
\bottomrule
\end{tabular*}
\endgroup
\caption{AC10 and RAPS under GPTQ and AWQ W4A4 with greedy main reasoning.
Acc. is accuracy (\%), and Tok. is mean total generated tokens including all probe outputs.
For each model, benchmark, and quantization method, the better value is bold and the other value is underlined.
N/A denotes an unavailable AC10 result, for which the RAPS values are left unranked.
}
\label{tab:ac10-comparison}
\end{table}

\paragraph{Accuracy and stopping cost.}
RAPS achieves higher accuracy in all 39 available comparisons in Table~\ref{tab:ac10-comparison}.
With equal weight across the available combinations of models and benchmarks, the mean gains are 13.47 percentage points under GPTQ and 11.88 under AWQ.
AC10 generates fewer tokens in 34 comparisons, but its shorter outputs come with lower accuracy.
For example, on Qwen27B GPTQ GPQA, AC10 uses 566 tokens at 56.06\% accuracy, compared with 5,599 tokens and 81.82\% for RAPS.
RAPS improves both metrics in four GPTQ comparisons and one AWQ comparison, including Qwen27B GPTQ AIME, where accuracy rises from 46.67\% to 69.17\% and tokens fall by 39.4\%.
\paragraph{Early agreement on incorrect answers.}
The short outputs and lower scores suggest that AC10 can stop on transient agreement early in reasoning.
Closely spaced sentence-boundary probes may repeatedly return the same incorrect answer before enough further reasoning has occurred to revise it.
Ten matches can therefore still trigger premature stopping and lower accuracy.
RAPS spaces checks according to question-specific risk and achieves higher accuracy with two agreeing answers.
These results also suggest that more agreements alone do not ensure answer quality, and probe spacing matters as well.

\clearpage
\section{Evaluation with Sampling}
\label{app:sampling}
We evaluate Qwen3.5-27B and Phi-4-reasoning-14B~\citep{abdin2025phi4reasoning} under GPTQ MXFP4 W4A4 on five benchmarks with sampled main reasoning.
We use temperature $0.7$, top-$p=0.8$, top-$k=20$, min-$p=0$, and a base random seed of 42.
The context limit is 32,768 tokens including the question and output, with tensor parallelism of two GPUs per task.

We use this comparison to assess whether RAPS also reduces generation cost and improves answer quality under sampling across two model families.

\begin{table}[!htbp]
\centering
\begingroup
\definecolor{samplingink}{RGB}{36,91,80}
\fontsize{10}{12}\selectfont
\setlength{\tabcolsep}{4pt}
\renewcommand{\arraystretch}{1.20}
\begin{tabular*}{\textwidth}{@{\extracolsep{\fill}}l*{4}{rr}@{}}
\toprule
Benchmark & \multicolumn{2}{c}{Vanilla} & \multicolumn{2}{c}{DEER} & \multicolumn{2}{c}{TRACE} & \multicolumn{2}{c}{\textcolor{samplingink}{\textbf{RAPS}}} \\
\cmidrule(lr){2-3}\cmidrule(lr){4-5}\cmidrule(lr){6-7}\cmidrule(l){8-9}
 & Acc.$\uparrow$ & Tok.$\downarrow$ & Acc.$\uparrow$ & Tok.$\downarrow$ & Acc.$\uparrow$ & Tok.$\downarrow$ & Acc.$\uparrow$ & Tok.$\downarrow$ \\
\midrule
\rowcolor{resultgroup}
\multicolumn{9}{l}{\strut\textbf{Qwen3.5-27B}} \\
GSM8K & \textbf{94.67} & 2,791 & 94.00 & 2,038 & 93.00 & \underline{1,707} & \underline{94.33} & \textbf{1,050} \\
MMLU-Pro & 79.00 & 5,956 & \underline{79.33} & 6,607 & \textbf{81.67} & \underline{4,945} & \textbf{81.67} & \textbf{1,905} \\
MATH-500 & 85.20 & 8,677 & 82.60 & 6,640 & \underline{85.80} & \underline{6,314} & \textbf{88.00} & \textbf{4,815} \\
AIME25 & 64.00 & 19,810 & 63.33 & 19,822 & \underline{65.33} & \underline{18,756} & \textbf{70.00} & \textbf{18,732} \\
GPQA Diamond & \underline{80.30} & 9,584 & \textbf{81.82} & 8,999 & 78.79 & \underline{7,573} & 77.78 & \textbf{4,127} \\
\addlinespace[4pt]
\rowcolor{resultgroup}
\multicolumn{9}{l}{\strut\textbf{Phi-4-reasoning-14B}} \\
GSM8K & \underline{91.67} & \underline{23,394} & 91.00 & 27,999 & 89.33 & 27,812 & \textbf{92.00} & \textbf{3,287} \\
MMLU-Pro & 63.67 & 7,434 & \underline{64.67} & 7,709 & \underline{64.67} & \underline{6,076} & \textbf{65.33} & \textbf{2,166} \\
MATH-500 & \underline{71.40} & 10,884 & 70.60 & 11,291 & \underline{71.40} & \underline{10,009} & \textbf{78.80} & \textbf{4,219} \\
AIME25 & 44.00 & \textbf{14,362} & 42.67 & 17,278 & \underline{44.67} & 14,969 & \textbf{47.33} & \underline{14,859} \\
GPQA Diamond & \underline{58.59} & 8,274 & 56.57 & 9,395 & \textbf{60.61} & \underline{6,655} & 55.05 & \textbf{4,003} \\
\bottomrule
\end{tabular*}
\endgroup
\caption{Sampling results under GPTQ MXFP4 W4A4.
Acc. is accuracy (\%) and Tok. is mean total tokens per question, including all probe outputs.
Bold and underline mark first and second place per model and task.
}
\label{tab:sampling-results}
\end{table}

RAPS achieves the lowest total-token cost in nine of the ten settings and the highest accuracy in seven, including ties (Table~\ref{tab:sampling-results}).
On MATH-500, it improves accuracy over Vanilla by 2.80 and 7.40 percentage points for Qwen and Phi, respectively, while reducing token cost by 44.5\% and 61.2\%.
On Phi GSM8K, it reduces tokens from 23,394 to 3,287 while increasing accuracy from 91.67\% to 92.00\%.
These results extend the benefits of RAPS to sampled reasoning, where scheduled answer checks can substantially shorten generation while preserving or improving answer quality across multiple tasks.

\clearpage
\section{Number of Consistent Probe Answers}
\label{app:consistency-count}
\paragraph{Protocol.}
We compare $k\in\{1,2,3,4\}$ under GPTQ MXFP4 W4A4 with greedy main reasoning on all four models.
With $k=1$, the first valid probe answer is submitted immediately, whereas larger $k$ requires $k$ consecutive valid answers to agree, with an invalid probe resetting the counter.
Checks begin at the assigned interval and repeat at that interval until early stopping or natural completion.
For each $k$, we reconstruct the counterfactual risk labels and independently retrain the estimator using the same calibration questions, hidden states, monotonic architecture, and three-fold regularization selection.
The interval candidates remain $\{500,1000,\ldots,8000\}$, with $\epsilon=0.03$ and the same maximum-interval fallback.
We compare the accuracy and total-token cost of the resulting policies, including all probe outputs.
Evaluation covers GSM8K, MATH-500, GPQA, AIME 2023--2026, and MMLU-Pro.
The MMLU-Pro questions come from the same 300-question set for all models.
The answer-loss rate is the fraction of Vanilla-correct questions made incorrect by early stopping.

This comparison accounts for the interval choices learned under each stopping rule.

\begin{table}[!htbp]
\centering
\begingroup
\fontsize{9.5}{11.5}\selectfont
\setlength{\tabcolsep}{3pt}
\renewcommand{\arraystretch}{1.12}
\begin{tabular*}{\textwidth}{@{\extracolsep{\fill}}lrrrrrr@{}}
\toprule
Model & $k$ & Acc.$\uparrow$ & Tok.$\downarrow$ & Mean gap & Probes & Loss$\downarrow$ \\
\midrule
Qwen3.5-27B & 1 & 91.60 & \textbf{2,790} & 3,296 & 0.40 & 1.17 \\
\rowcolor{resultgroup}
 & 2 & \underline{92.46} & \underline{3,530} & 2,067 & 0.99 & \underline{0.29} \\
 & 3 & \textbf{92.59} & 3,649 & 1,472 & 1.66 & \textbf{0.15} \\
 & 4 & \underline{92.46} & 3,781 & 1,151 & 2.23 & \underline{0.29} \\
\addlinespace[5pt]
Qwen3.5-35B-A3B & 1 & 89.13 & \textbf{2,512} & 2,591 & 0.67 & 2.46 \\
\rowcolor{resultgroup}
 & 2 & 90.15 & \underline{3,263} & 1,450 & 1.80 & 1.54 \\
 & 3 & \underline{90.81} & 3,685 & 1,142 & 2.54 & \underline{0.68} \\
 & 4 & \textbf{91.01} & 3,730 & 834 & 3.33 & \textbf{0.37} \\
\addlinespace[5pt]
GLM-4.7-Flash & 1 & 81.29 & \textbf{2,127} & 2,984 & 0.31 & 1.59 \\
\rowcolor{resultgroup}
 & 2 & 82.11 & \underline{2,827} & 1,479 & 1.11 & \underline{0.82} \\
 & 3 & \textbf{82.19} & 3,002 & 989 & 1.86 & \textbf{0.77} \\
 & 4 & \underline{82.15} & 3,279 & 871 & 2.50 & \underline{0.82} \\
\addlinespace[5pt]
Ministral-3-14B & 1 & 83.50 & \textbf{3,822} & 5,288 & 0.50 & 2.80 \\
\rowcolor{resultgroup}
 & 2 & \textbf{84.61} & 4,129 & 2,247 & 1.32 & \textbf{1.72} \\
 & 3 & \underline{84.32} & \underline{3,961} & 1,224 & 2.49 & 2.01 \\
 & 4 & \underline{84.32} & 4,474 & 1,068 & 3.46 & \underline{1.79} \\
\bottomrule
\end{tabular*}
\endgroup
\caption{Consistency-count ablation with a separately trained risk estimator for each $k$.
All metrics pool the five benchmarks with equal weight per question.
Acc. and Loss are accuracy and answer-loss rate in percent, Tok. includes all executed probe outputs, and Probes is the mean number of executed probes.
Mean gap describes the assigned interval, including questions that finish before the first probe.
Shading marks the default $k=2$, with best and second-best accuracy, token cost, and answer-loss rate within each model in bold and underlined.
}
\label{tab:consistency-overall}
\end{table}

\paragraph{Joint adaptation of count and interval.}
As $k$ increases, the mean selected interval falls on every model (Table~\ref{tab:consistency-overall}).
Moving from $k=1$ to $k=2$ improves pooled accuracy by 0.82--1.11 percentage points and reduces answer losses on all four models.
Further confirmations bring small pooled accuracy gains on Qwen3.5-27B and GLM, while Qwen MoE benefits more from $k=3$ or $4$ and Ministral reaches its highest pooled accuracy at $k=2$.
We default to two-answer agreement, improving reliability over a single answer with fewer confirmations than larger counts require.

\clearpage
\subsection{GSM8K and AIME}

GSM8K and AIME provide a comparison between everyday mathematical problems and competition mathematics for each model.
We report the assigned interval alongside accuracy and actual total tokens to show how the schedule affects execution.

\begin{table}[!htbp]
\centering
\begingroup
\fontsize{9}{11}\selectfont
\setlength{\tabcolsep}{3pt}
\renewcommand{\arraystretch}{1.12}
\begin{tabular*}{\textwidth}{@{\extracolsep{\fill}}lrrrrrrr@{}}
\toprule
Model & $k$ & \multicolumn{3}{c}{GSM8K} & \multicolumn{3}{c}{AIME 2023--2026} \\
\cmidrule(lr){3-5}\cmidrule(l){6-8}
 & & Acc.$\uparrow$ & Tok.$\downarrow$ & Mean gap & Acc.$\uparrow$ & Tok.$\downarrow$ & Mean gap \\
\midrule
Qwen3.5-27B & 1 & 96.29 & \textbf{1,235} & 1,646 & 60.83 & \textbf{8,187} & 7,992 \\
\rowcolor{resultgroup}
 & 2 & \underline{96.59} & \underline{1,426} & 1,097 & \textbf{70.00} & \underline{15,637} & 6,567 \\
 & 3 & \textbf{96.66} & 1,512 & 831 & \underline{69.17} & 16,198 & 4,588 \\
 & 4 & 96.51 & 1,591 & 736 & \underline{69.17} & 16,292 & 3,154 \\
\addlinespace[5pt]
Qwen3.5-35B-A3B & 1 & 96.21 & \underline{1,142} & 1,295 & 54.17 & \textbf{8,296} & 8,000 \\
\rowcolor{resultgroup}
 & 2 & 96.36 & \textbf{1,034} & 517 & \textbf{60.83} & 19,935 & 7,513 \\
 & 3 & \underline{96.66} & 1,301 & 503 & \underline{60.00} & 21,652 & 6,063 \\
 & 4 & \textbf{96.74} & 1,522 & 503 & \textbf{60.83} & \underline{19,807} & 2,958 \\
\addlinespace[5pt]
GLM-4.7-Flash & 1 & 90.14 & \textbf{842} & 1,207 & 28.33 & \textbf{7,837} & 7,954 \\
\rowcolor{resultgroup}
 & 2 & 90.14 & \underline{892} & 622 & \textbf{43.33} & 17,857 & 5,783 \\
 & 3 & \underline{90.52} & 963 & 538 & \underline{41.67} & \underline{17,726} & 2,858 \\
 & 4 & \textbf{90.60} & 1,079 & 629 & 39.17 & 18,087 & 1,621 \\
\addlinespace[5pt]
Ministral-3-14B & 1 & \textbf{94.84} & 2,695 & 4,345 & 30.83 & \textbf{8,796} & 8,000 \\
\rowcolor{resultgroup}
 & 2 & \underline{94.77} & \textbf{2,217} & 1,586 & \underline{44.17} & 19,822 & 6,646 \\
 & 3 & \textbf{94.84} & \underline{2,283} & 1,016 & \textbf{45.00} & \underline{18,467} & 2,600 \\
 & 4 & \textbf{94.84} & 2,780 & 998 & \textbf{45.00} & 19,156 & 1,642 \\
\bottomrule
\end{tabular*}
\endgroup
\caption{Consistency counts on GSM8K and AIME with independently retrained adaptive scheduling.
Each model uses 1,319 GSM8K questions and 120 AIME questions.
Formatting follows Table~\ref{tab:consistency-overall}, with accuracy and token cost ranked within each model and benchmark.
}
\label{tab:consistency-tasks}
\end{table}

\paragraph{Task-level comparison.}
Across all four models, $k=1$ yields AIME accuracy 6.66--15.00 percentage points below $k=2$, whereas GSM8K accuracy differs by at most 0.30 points between the two settings (Table~\ref{tab:consistency-tasks}).
AIME accounts for only about 5\% of the pooled questions, compared with 54\% for GSM8K, so its substantial accuracy gap has a limited effect on the aggregate score.
The task-level results show that a second probe provides valuable confirmation for difficult mathematical reasoning, even when pooled scores appear similar.

\paragraph{Confirmation for difficult reasoning.}
For AIME, the $k=1$ estimators already select mean intervals of 7,954--8,000 tokens, close to the candidate maximum.
Switching to two-answer agreement reduces the number of correct answers lost from 11, 5, 8, and 15 to 0, 0, 0, and 2 for Qwen27B, Qwen MoE, GLM, and Ministral, respectively.
The denominators are 69, 47, 37, and 50 Vanilla-correct AIME questions, respectively.
On AIME, the extra computation substantially reduces answer-loss risk.
The interval sets when checks begin, while repeated agreement tests whether the answer remains stable.

\paragraph{What the smaller intervals mean.}
For Qwen27B, the mean assigned interval falls from 3,296 tokens at $k=1$ to 1,151 at $k=4$, while mean executed probes rise from 0.40 to 2.23.
More frequent checks provide more opportunities for confirmation, but the run still waits for the required number of agreeing answers.
At $k=2$, probe outputs account for only about 0.26--0.45\% of total tokens across models in this ablation.
Most of the cost difference reflects additional main-trajectory generation while waiting for answers to agree.

\clearpage
\section{Probe Interval and Answer-Loss Risk}
\label{app:interval-risk-trend}

We examine how the probe interval affects accuracy and answer-loss risk while keeping the two-consecutive-answer agreement rule fixed.
The evaluation covers four GPTQ W4A4 models on GSM8K, MATH-500, MMLU-Pro, GPQA Diamond, and AIME 2023--2026.
All curves use fixed intervals without a learned scheduler.

\begin{figure}[htbp]
\centering
\includegraphics[width=0.98\textwidth]{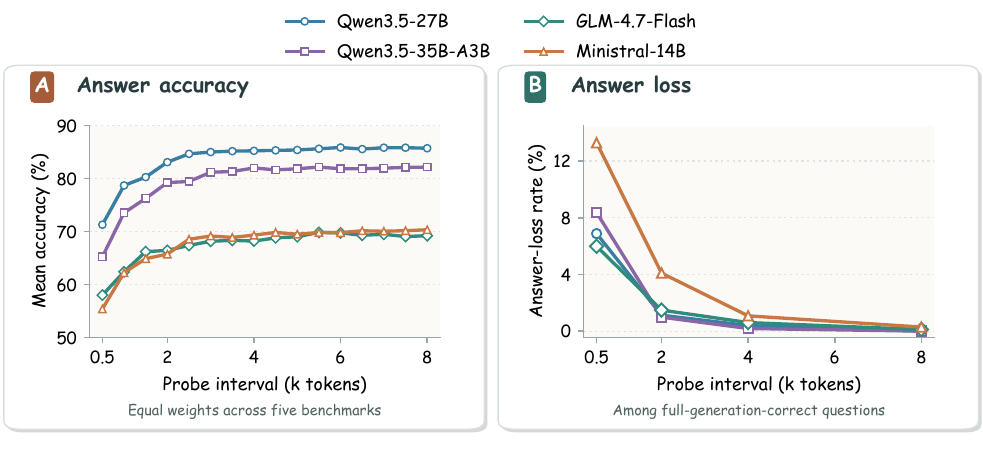}
\caption{Fixed-interval evidence for the interval effect on answer-loss risk.
(A) Accuracy averaged equally over five benchmarks at all 16 intervals from 500 to 8,000 tokens.
(B) Answer-loss rates pooled over full-generation-correct questions at four evaluated intervals.
Points are measured values connected without smoothing, with two consecutive matching answers required throughout.
}
\label{fig:interval-risk-trend}
\end{figure}

Figure~\ref{fig:interval-risk-trend}A shows a pronounced accuracy increase as short intervals widen, followed by a plateau with small local fluctuations.
Increasing the interval from 500 to 8,000 tokens raises mean accuracy by 11.21--16.93 percentage points across the four models.

To measure the risk targeted by our training labels directly, we also count questions that full generation answers correctly but the fixed-interval strategy answers incorrectly.
Let $\mathcal D_{\mathrm{eval}}^{+}$ contain the full-generation-correct evaluation questions and let $y(q,g)$ denote the corresponding answer-loss indicator at interval $g$.
The empirical answer-loss rate is
\begin{equation}
\widehat R(g)=\frac{1}{|\mathcal D_{\mathrm{eval}}^{+}|}
\sum_{q\in\mathcal D_{\mathrm{eval}}^{+}} y(q,g).
\label{eq:empirical-interval-risk}
\end{equation}
Figure~\ref{fig:interval-risk-trend}B shows that this rate decreases at every successive measured interval for all four models, from 5.98--13.28\% at 500 tokens to 0--0.29\% at 8,000 tokens.
These aggregate trends motivate the non-increasing interval effect in Equation~\ref{eq:probe-risk}.
We encode this regularity as a shared inductive bias on predicted risk scores, while question representations determine the question-specific baseline risk.

\paragraph{Monotonic risk estimation.}
For a fixed question $q$, $s_\phi(q)$ is independent of $g$, and doubling the interval reduces the risk logit by $\alpha$.
Since $\sigma'(z)=\sigma(z)(1-\sigma(z))$, differentiating Equation~\ref{eq:probe-risk} gives
\begin{equation}
\begin{aligned}
\frac{\partial r_\phi(q,g)}{\partial g}
&=\sigma'\!\left(z_\phi(q,g)\right)\left(-\frac{\alpha}{g\ln 2}\right)\\
&=-\frac{\alpha}{g\ln 2}\,r_\phi(q,g)\left(1-r_\phi(q,g)\right)\leq 0.
\end{aligned}
\label{eq:monotonic-risk}
\end{equation}
With $g>0$, $\alpha\geq 0$, and $0<r_\phi(q,g)<1$, the predicted risk score is non-increasing in the interval.
Consequently, once a candidate interval meets the risk-score threshold, all larger candidates meet it as well.
The rule in Equation~\ref{eq:interval-selection} selects the first feasible candidate, with question-specific baseline scores determining where the threshold is reached.

\clearpage
\section{Risk Supervision and Regularization}
\label{app:risk-head-design}
We examine how the training objective and $L_2$ regularization contribute to effective probe scheduling.
The comparison covers four GPTQ W4A4 models on GSM8K, MATH-500, MMLU-Pro, GPQA Diamond, and AIME 2023--2026, using all 2,437 questions per model with the same candidate intervals and two-answer agreement rule.

\subsection{Risk Supervision versus Direct Interval Classification}
Direct classification uses a linear softmax head with $L_2$ regularization, assigning each full-generation-correct calibration question to the shortest interval whose policy returns a correct answer.
It selects an interval by the highest class score, while RAPS learns answer-loss risk across all candidate intervals.

\begin{table}[!htbp]
\centering
\begingroup
\small
\setlength{\tabcolsep}{5pt}
\renewcommand{\arraystretch}{1.12}
\begin{tabularx}{\textwidth}{@{}l*{5}{>{\centering\arraybackslash}X}@{}}
\toprule
Method & Qwen-27B & Qwen-MoE & GLM-Flash & Ministral-14B & Mean \\
\midrule
\multicolumn{6}{@{}l}{\textit{Accuracy (\%) $\uparrow$}} \\
Vanilla & 84.41 & 66.72 & 74.76 & 57.16 & 70.76 \\
Direct classification & 86.17 & 83.34 & 77.14 & 77.02 & 80.92 \\
RAPS w/o $L_2$ & 86.54 & 83.87 & 77.68 & 77.19 & 81.32 \\
\rowcolor{resultgroup}
RAPS & \textbf{91.67} & \textbf{89.37} & \textbf{82.15} & \textbf{85.47} & \textbf{87.17} \\
\addlinespace[5pt]
\multicolumn{6}{@{}l}{\textit{Total tokens $\downarrow$}} \\
Vanilla & 6,598 & 12,729 & 7,772 & 15,157 & 10,564 \\
Direct classification & \textbf{1,246} & \textbf{1,197} & \textbf{1,147} & \textbf{1,369} & \textbf{1,240} \\
RAPS w/o $L_2$ & 1,387 & 1,375 & 1,252 & 1,480 & 1,374 \\
\rowcolor{resultgroup}
RAPS & 3,582 & 3,991 & 2,883 & 4,193 & 3,662 \\
\bottomrule
\end{tabularx}
\endgroup
\caption{Accuracy and total-token cost over five benchmarks and 2,437 questions per model.
Metrics pool all questions, tokens include probe outputs, and Mean averages the four models.
Shading marks RAPS, and bold marks the best value in each column and metric.
}
\label{tab:risk-head-design}
\end{table}

Direct classification selects 500 tokens for 99.97\% of questions and loses 574 Vanilla-correct answers, compared with 74 for RAPS.
The aggregate accuracy gap in Table~\ref{tab:risk-head-design} is 6.25 percentage points.
Training both heads on identical labelable questions retains a 5.09--7.88 point advantage for risk-based scheduling across the four models.
RAPS achieves higher accuracy and lower generation cost than Vanilla, while preserving more correct answers than either ablation.

\subsection{The Role of $L_2$ Regularization}
We remove only the $L_2$ penalty and retrain the risk estimator, retaining the risk labels, nonnegative interval slope, and decision threshold $\epsilon=0.03$.

\begin{table}[!htbp]
\centering
\begingroup
\small
\setlength{\tabcolsep}{4pt}
\renewcommand{\arraystretch}{1.12}
\begin{tabular*}{\textwidth}{@{\extracolsep{\fill}}lrrrrrr@{}}
\toprule
 & \multicolumn{2}{c}{Training BCE} & \multicolumn{2}{c}{Validation BCE} & \multicolumn{2}{c}{Correct answers lost} \\
\cmidrule(lr){2-3}\cmidrule(lr){4-5}\cmidrule(l){6-7}
Model & RAPS & w/o $L_2$ & RAPS & w/o $L_2$ & RAPS & w/o $L_2$ \\
\midrule
Qwen-27B & 0.116 & 0.053 & 0.200 & 0.856 & 8 & 136 \\
Qwen-MoE & 0.118 & 0.040 & 0.225 & 1.009 & 36 & 127 \\
GLM-Flash & 0.101 & 0.033 & 0.112 & 0.376 & 12 & 97 \\
Ministral-14B & 0.121 & 0.049 & 0.148 & 0.569 & 18 & 181 \\
\bottomrule
\end{tabular*}
\endgroup
\caption{Effect of $L_2$ regularization on risk estimation and answer preservation.
BCE excludes the regularization term and is measured on risk labels from full-generation-correct questions.
Correct answers lost counts questions that Vanilla answers correctly but the stopping strategy answers incorrectly.
}
\label{tab:risk-head-regularization}
\end{table}

Without regularization, training BCE decreases on all four models, but validation BCE rises (Table~\ref{tab:risk-head-regularization}).
The selected intervals also become much shorter, and the number of lost correct answers increases from 74 to 541.
Regularization thus improves risk generalization and preserves more correct answers.
Across these five benchmarks, RAPS achieves 87.17\% pooled accuracy and reduces total tokens by 65.3\% relative to Vanilla.

\end{document}